\pdfoutput=1
\documentclass[letterpaper]{article} 
\usepackage{aaai2027} 
\usepackage[hyphens]{url} 
\usepackage{graphicx} 
\usepackage{natbib} 
\usepackage{caption} 
\usepackage{amsmath}
\usepackage{amssymb}
\usepackage{booktabs}
\usepackage{subcaption} 
\usepackage{multirow}
\usepackage[table]{xcolor}
\usepackage{tcolorbox}
\usepackage{enumitem}

\newcommand{\method}{\textsc{CoFE}}

\title{CoFE: Advancing Visual Document Understanding with Coarse-plus-Fine Encoding in Multimodal Large Language Models}
\author{
    Jiaxin Duan\textsuperscript{\rm 1},
    Shuai Zhao\textsuperscript{\rm 1},
    Dian Jiao\textsuperscript{\rm 1},
    Jiabing Leng\textsuperscript{\rm 2}\corresponding
}
\affiliations{
    \textsuperscript{\rm 1}China Electronics Cloud Technology Co., Ltd., \textsuperscript{\rm 2}Peking University\\
    jiaxdan@gmail.com, t.zhaosh@gmail.com, 554848018@qq.com, lengjiabing26@stu.pku.edu.cn
}

\begin{document}

\maketitle

\begin{abstract}
This paper studies visual document understanding (VDU), in which a multimodal large language model (MLLM) performs reading comprehension directly on scanned documents without preceding OCR-based parsing. We disclose a conflict in prevalent visual encoders: \textbf{non-native-resolution encoding} compacts the visual context by sacrificing image definition, whereas \textbf{native-resolution encoding} preserves fine details but suffers context overhead. We address this with CoFE, an MLLM augmentation and fine-tuning framework built upon Coarse-plus-Fine differential-resolution Encoding. Inspired by human scanning a thumbnail, thereby locating informative regions, CoFE 1) branches the visual stream with resolution-conditioned LoRA and encodes a page at native and thumbnail resolutions, 2) reduces native-resolution features through cascaded learnable-query resampling and thumbnail-gated masking, and 3) concatenates the reduced features with thumbnail features and re-encodes their positions in a reconstructed 2D coordinate space. By tuning only lightweight modules, CoFE compensates for details omitted by the thumbnail with a few abstract tokens while preserving compact input. We align the augmented visual encoder through OCR supervision scheduled by information volume and then fine-tune the LLM through resolution-differential on-policy self-distillation (RD-OPSD). The compact representation further unlocks reinforcement learning with verifiable rewards for VDU-oriented optimization. Consequently, CoFE compresses the context of Qwen3-VL by nearly $5\times$ while achieving a 13\% gain over mPLUG-DocOwl2. At 8B scale, it improves the previous best scores by 0.7\% to 5.5\% across six VDU benchmarks and exceeds vanilla Qwen3-VL by 6.16 and 9.99 points on two long-text benchmarks, without context overflow.
\end{abstract}

\begin{links}
    \link{Code}{https://github.com/Xigmoid/CoFE}
\end{links}

\section{Introduction}

Document understanding is a fundamental capability of large language models, supporting information retrieval~\cite{mathew2022infographicvqa}, form analysis~\cite{masry2022chartqa}, report reading~\cite{singh2019textvqa}, and knowledge-intensive decision-making~\cite{zhang2026pathoagenticrag}. Real-world documents are commonly archived and distributed as PDFs whose pages combine text, layout, tables, charts, and other visual elements. Earlier LLM-based systems first converted such pages into machine-readable text through optical character recognition (OCR). This pipeline inevitably discards information: recognition and reading-order errors can mislead downstream reasoning. Additionally, visual elements such as charts and information graphics cannot be faithfully represented by plain text. With the recent emergence of multimodal LLMs, visual document understanding (VDU) attracts increasing interest. It asks an MLLM to directly read and reason over images rendered from document pages without an external parser~\cite{ye2023mplugdocowl,hu2024mplugdocowl15,liao2024doclayllm}.

\begin{figure}[!t]
\centering
\begin{subfigure}[b]{0.95\linewidth}
\centering
\includegraphics[width=\linewidth]{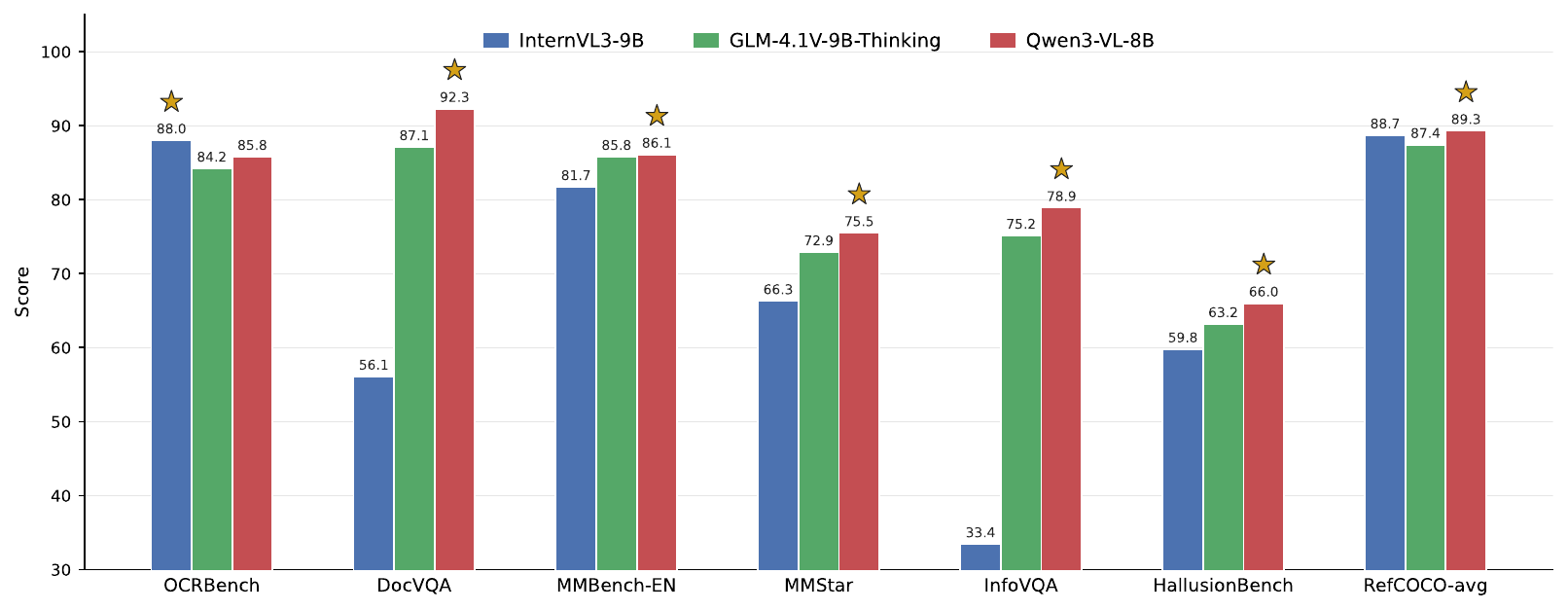} 
\caption{Comparison results on seven VDU benchmarks.}
\label{fig:sub_top}
\end{subfigure}
\begin{subfigure}[b]{0.95\linewidth}
\centering
\includegraphics[width=\linewidth]{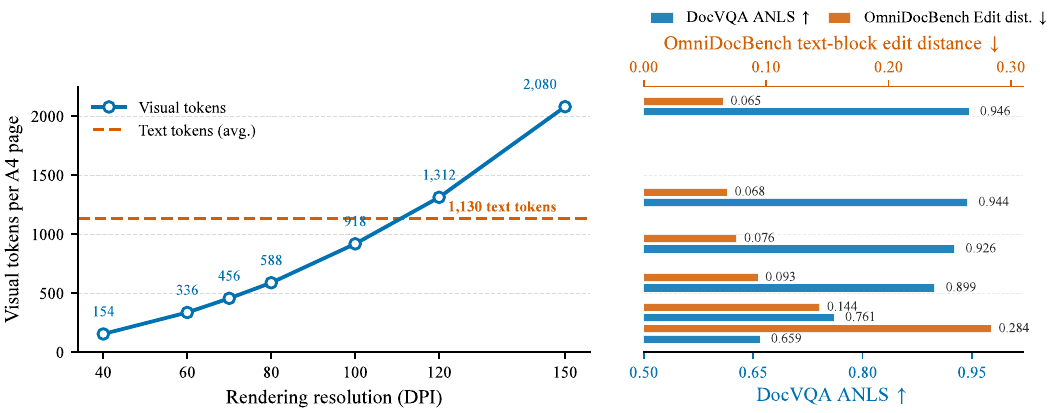} 
\caption{Qwen3-VL's DocVQA scores vs. visual tokens count.}
\label{fig:sub_bottom}
\end{subfigure}
\caption{Empirical evidence of the resolution-context conflict. 
Native-resolution encoding leads to better performance than non-native encoders (\textit{upper}).
Higher-resolution input brings increased performance and context overhead (\textit{lower}).
}
\label{fig:motivation}
\end{figure}

The effectiveness of this OCR-free paradigm depends critically on how the page is tokenized and encoded. From this view, existing MLLMs are categorized into three groups.
Models with \emph{fixed-resolution encoders}, such as LLaVA~\cite{liu2023llava} and InstructBLIP~\cite{dai2023instructblip}, resize an image to the predefined input size of their vision tower. While this leads to short context, resizing removes small text and thin structural cues, which prevents fine-grained recognition. 
To address this, InternVL~\cite{chen2024internvl}, DeepSeek-VL~\cite{lu2024deepseekvl}, and the DocOwl~\cite{hu2025mplugdocowl2} family leverage \emph{non-native dynamic-resolution encoders}. They combine a resized low-definition global overview with resized high-definition grids, where grid size offers a practical trade-off between detail and context length. However, cropping a page into grids interrupts its context, obstructing global semantics in information-extensive reasoning. 
\emph{Native dynamic-resolution encoders}, adopted in Qwen2-VL and its descendants~\cite{wang2024qwen2vl,qwen2025qwen3vl}, avoid resizing and cropping: they instead tokenize the original input image into fix-size little patches, so larger and clearer pages produce longer visual sequences. 
Our evaluations in Figure~\ref{fig:motivation} demonstrate that: 1) under comparable model sizes, native-resolution encoding substantially outperforms fixed or non-native-resolution encoding on VDU and OCR; Qwen3-VL achieves the best performance on six of the seven benchmarks. 2) Increasing the rendering DPI of a document persistently improves DocVQA scores while simultaneously increasing the number of visual tokens.


These observations expose a dilemma. While performing native-resolution encoding on high-DPI inputs effectively scales model performance by retaining semantic details, the resulting long visual context sharply increases memory and computation cost. 
For a multi-page PDF, visual tokens can occupy most of the model context before reasoning begins. More importantly, this overhead prevents compute-intensive post-training (typically on-policy distillation~\cite{yuan2026visionopd,wei2026zooming} and reinforcement learning~\cite{shao2024deepseekmath}) from being applied to VDU. Existing compression methods, such as HVFA~\cite{park2024hvfa} and mPLUG-DocOwl2~\cite{hu2025mplugdocowl2}, use cross-attention to merge high-definition grid features into a low-definition global stream. Although workable, their cropped images still suffer from interrupted context; in addition, encoding both a global image and its high-resolution crops introduces considerable \textit{visual-end} computational overhead. 

Our core idea stems from human reading: a reader usually scans a thumbnail to locate information-rich but illegible regions, where they only probe for the missing details.
Results in Figure 1 provide further evidence: Qwen3-VL remains reasonably capable on A4 pages rendered at 40 DPI, while gains brought by definition are marginal above 120 DPI. 
Together, these findings suggest that an MLLM needs to understand the low-resolution page globally and inspect the native-resolution page only for details that remain unclear.
We propose \method{}, an augmentation and fine-tuning framework that advances VDU through \underline{Co}arse-plus-\underline{F}ine \underline{E}ncoding. \method{} transforms \textit{native-resolution encoding} in existing MLLMs to \textit{differential-resolution encoding} by combining two key innovative mechanisms:
\emph{dual-stream encoding} (DSE) first renders each page as a low-DPI thumbnail and a high-DPI native-resolution image, respectively. The pretrained visual path encodes the native view, while a resolution-conditioned LoRA branch adapts the same backbone to the thumbnail. 
Then, \emph{differential-resolution feature fusion} (DRFF) uses learnable-query attention to resample both streams and a thumbnail-conditioned gate to retain only high-resolution details that the coarse stream fails to express.
The extracted detail features are concatenated with the encoded thumbnail and assigned positions in a reconstructed 2D coordinate system. Notably, DSE and DRFF are conducted at both intermediate and final visual layers, preserving compatibility with advanced techniques, like DeepStack~\cite{bai2023qwenvl}. This design saves approximately 4$\times$ the MLLM visual context with only lightweight parameters attached to its native visual path.

To coordinate the overall architecture, we first freeze the original MLLM and train only the visual extension modules on OCR examples with information volume scheduling. After that, we freeze the aligned visual component and fine-tune the LLM through resolution-differential on-policy self-distillation (RD-OPSD). The native model acting as teacher privileges high-DPI input to supervise a context-compact \method{} student on its own output. 
For this, we synthesize questions whose answers demonstrate substantial deviation when shifting the input resolution from high to low, thereby focusing the calibration on definition-sensitive evidence without requiring manually annotated answers.
Finally, the compact context of CoFE enables reinforcement learning with verifiable rewards to strengthen VDU reasoning.

Our contributions are summarized as follows:
\begin{itemize}
  \item We introduce \method{}, a novel MLLM augmentation and fine-tuning framework that mirrors the human reading habit: first understand a thumbnail, then recover unresolved details from the native-resolution page.
  \item We develop DSE in MLLMs via resolution-conditioned LoRA and fuse features from differential definitions by combining learnable-query resampling, thumbnail-gated masking, and position re-encoding. This compresses context by $\sim 5\times$, adding only millions of extra parameters.
  \item We propose a staged alignment framework for CoFE, orchestrating supervised information-volume-scheduling OCR and self-supervised RD-OPSD, followed by RLVR. The resulting model, developed on Qwen3-VL with 8B parameters, achieves the best scores across six VDU benchmarks; it also eliminates context overflow on two long-context benchmarks, while improving the baseline's accuracy by 6.16 and 9.99 points on average. 
\end{itemize}

\section{Related Work}

\subsection{Visual Document Understanding}

VDU requires an MLLM to recognize document content, preserve spatial structure, and reason over text and visual elements without relying on an external OCR parser. The typical tasks widely cover scanned-page question answering~\cite{mathew2021docvqa}, infographics~\cite{mathew2022infographicvqa}, as well as understanding of tables~\cite{pasupat2015wtq}, charts~\cite{chen2020tabfact,masry2022chartqa}, and scene text~\cite{singh2019textvqa}. Specialized models improve these abilities through document-oriented pretraining~\cite{liao2024doclayllm}, instruction tuning~\cite{ye2023mplugdocowl}, structural augmentation~\cite{hu2024mplugdocowl15,hu2025mplugdocowl2,park2024hvfa}, and layout supervision~\cite{luo2024layoutllm}.

\begin{figure}
\centering
\includegraphics[width=\linewidth]{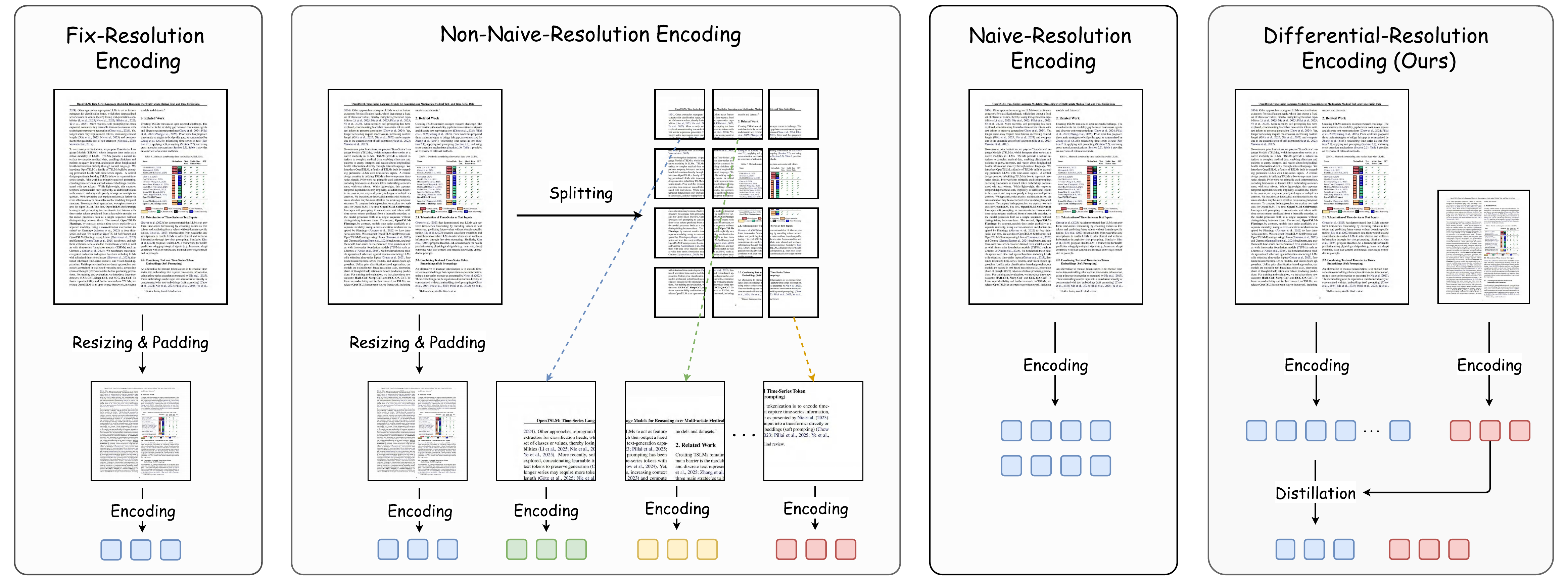}
\caption{Comparison of fixed-resolution encoding, non-native resolution encoding, native resolution encoding, and our differential-resolution encoding.}
\label{fig:teaser}
\end{figure}

The visual context cost of these models is determined by their encoding paradigm. As demonstrated in Figure~\ref{fig:teaser}, fixed-resolution models reshape the input image to a fixed ViT canvas \cite{li2022blip,dai2023instructblip,liu2023llava}. Non-native dynamic-resolution models encode a resized overview and a variable number of scaled local grids \cite{chen2024internvl,lu2024deepseekvl}. Native dynamic-resolution models instead encode a global image, allowing visual context to grow with the input definition \cite{wang2024qwen2vl,qwen2025qwen3vl}. \method{} introduces a fourth paradigm: differential-resolution encoding. In this setting, both the native page and its thumbnail are encoded without grid cropping, and only the tokenized thumbnail and a small set of high-resolution abstract tokens are fed to the LLM. This design retains global continuity, avoids multiple cooperative encoders, and saves $>$1,000 visual tokens per A4 page compared to native encoding.

\subsection{Visual Context Compression of MLLMs}

Visual context compression approaches follow two major routes. \emph{Architecture-enhance methods} merge local features of high-resolution grids into a compact global representation. HVFA~\cite{park2024hvfa} hierarchically aggregates cropped high-resolution features. mPLUG-DocOwl2~\cite{hu2025mplugdocowl2} compresses multi-page document features through cross-attention. These methods effectively preserve details within a low-resolution token budget, but their global-local encoding inherits context interruption from grid cropping. Encoding many cropped grids in parallel also creates substantial computational overhead. \emph{Post-training methods} retain the architecture and force the model to recognize lower-definition input. Glyph~\cite{cheng2026glyph} scales context windows through visual-text compression, while fine-detail distillation transfers information from zoomed~\cite{wei2026zooming} or high-resolution teachers~\cite{yuan2026visionopd}. However, their performance remains bounded by visual evidence that survives low-resolution rendering. 
In contrast, \method{} preserves global encoding at both resolutions and mixes thumbnail semantics with reconstructed native-resolution details, avoiding both grid discontinuity and irreversible pixel loss.

\section{Coarse-plus-Fine Encoding}

\subsection{Framework Overview}

\begin{figure*}
\centering
\includegraphics[width=0.95\linewidth]{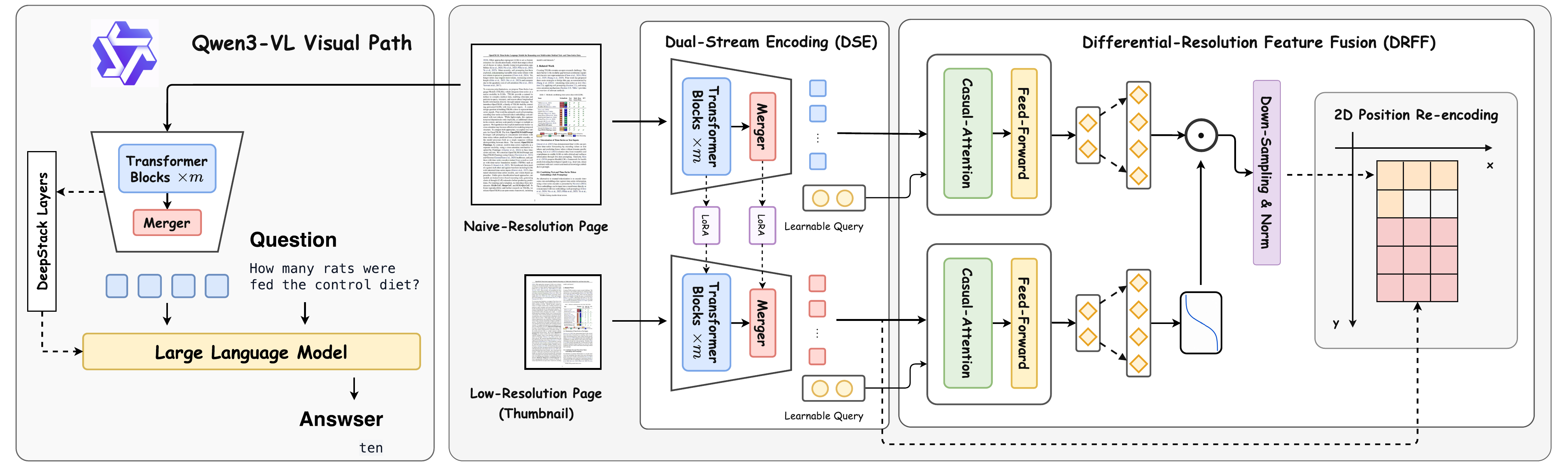}
\caption{Architecture of \method{}. DSE preserves the pretrained visual path on native-resolution input and adds a thumbnail branch via LoRA adaptor. DRFF treats the native view as a source of details missing from the thumbnail rather than as a second complete page representation. The same fusion is applied to the final and DeepStack features of Qwen3-VL.}
\label{fig:architecture}
\end{figure*}

Native-resolution encoding is especially expensive for long PDFs. For an A4 page rendered at 120 DPI, Qwen3-VL produces approximately 1,320 visual tokens after patching and spatial merging (see Figure~\ref{fig:motivation}); this cost accumulates linearly over pages. 
\method{} addresses this overload by combining the conditionally distilled native features of an image and its low-resolution features. 
Given a document page $I$, we render its native-resolution view $I^h=\mathcal{R}_{r_h}(I)$ and thumbnail $I^l=\mathcal{R}_{r_l}(I)$, where $r_h=120$ DPI and $r_l=40$ DPI in default. A shared visual backbone encodes both views, a DRFF module extracts compact differential features, and position re-encoding constructs the final visual sequence:
\begin{equation}
  (I^h,I^l)\rightarrow(H^h,H^l)\rightarrow(Z^d,Z^l)
  \rightarrow\widetilde{Z}\rightarrow\mathrm{LLM},
\end{equation}
where $H^h$ and $H^l$ are native and thumbnail features, $Z^d$ is the compact native-resolution detail representation, $Z^l$ is the thumbnail representation, and $\widetilde{Z}$ is their position-aligned fusion. Figure~\ref{fig:architecture} illustrates the complete information flow.

\subsection{Dual-Stream Encoding}
CoFE augments Qwen3-VL by branching its visual stream. 
The native-resolution stream (NRS) follows the pre-trained visual path. For an $H\times W$ page, the vision encoder produces a patch sequence, and the spatial merger reduces its length by a factor of 4 with a merge ratio of 2. The low-resolution stream (LRS) processes the thumbnail through the same patch embedding and encoder backbone, but activates trainable low-rank adapters in the encoder and merger. The two feature sequences are
\begin{equation}
  H^h=F^h_{\theta}(I^h)\in\mathbb{R}^{S_h\times d_v},\quad
  H^l=F^l_{\theta}(I^l)\in\mathbb{R}^{S_l\times d_v}.
\end{equation}

To branch the information flow without copying or modifying the pretrained backbone, we use resolution-conditioned LoRA \cite{hu2022lora}. For a linear projection $W$, branch $b\in\{h,l\}$ computes
\begin{equation}
  \phi_b(X)=XW^\top+
  \mathbb{I}[b=l]\frac{\alpha}{r}XA^\top B^\top,
  \label{eq:lora}
\end{equation}
where $A\in\mathbb{R}^{r\times d_{\mathrm{in}}}$ and $B\in\mathbb{R}^{d_{\mathrm{out}}\times r}$ are trainable low-rank matrices. The adapter is active only for the LRS. Hence, the NRS exactly preserves the pretrained encoder behavior, whereas the LRS learns the distribution shift caused by low-definition rendering. The adapter remains branch-conditioned at inference and is prevented from merging into $W$.
The LRS merger converts thumbnail features into compact global tokens:
\begin{equation}
  Z^l=\operatorname{LN}(M_l(H^l))
  \in\mathbb{R}^{T_l\times d_m},\quad T_l=S_l/m_l^2,
\end{equation}
where $m_l$ is the thumbnail merge factor. $Z^l$ describes the page layout, large text, and coarse semantics. The much longer NRS is not passed directly to the LLM; it supplies fine evidence to DRFF.

\subsection{Differential-Resolution Feature Fusion}

The central role of DRFF is to compensate for information omitted by the thumbnail using only a few additional abstract tokens. Directly concatenating both streams would repeat global content and restore the long-context problem. We instead use learnable-query attention (LQA) to resample both feature banks into a common fixed-length space. 

Let $Q^h,Q^l\in\mathbb{R}^{N_q\times d_v}$ be branch-specific learnable queries. Cross-attention produces
\[
U^h=\operatorname{Attn}(Q^h,H^h,H^h),\quad
  U^l=\operatorname{Attn}(Q^l,H^l,H^l).
\]
$U^h$ collects native-resolution evidence, whereas $U^l$ summarizes which content is already visible in the thumbnail. A thumbnail-conditioned mask then filters the NRS:
\begin{equation}
  G=\sigma(W_gU^l+b_g),\quad
  D=(1-G)\odot U^h.
  \label{eq:gate}
\end{equation}
Large gate values suppress native-resolution content that the thumbnail already represents; small values retain details that remain illegible or ambiguous at low DPI. A feed-forward projection maps these differential features to the LLM dimension:
\begin{equation}
  Z^d=\operatorname{LN}(\operatorname{FFN}(D))
  \in\mathbb{R}^{N_q\times d_m}.
\end{equation}
We use $N_q=128$ in our default configuration. 
The NRS, therefore, contributes a fixed number of abstract tokens since the native size of a document page is fixed in our setting.

\subsection{Position Re-Encoding}

Directly joining $Z^d$ and $Z^l$ causes mismatched spatial semantics as thumbnail tokens reflect regular 2-D grids, whereas LQA-extracted detail tokens fail to correspond one-to-one with image patches. Assigning the concatenated sequence the scalar positions $0,1,\ldots,N_q+T_l-1$ would collapse the visual layout into one dimension and depart from the 2-D position structure on which Qwen3-VL is pretrained. Therefore, we construct a \textit{virtual composite grid} that preserves the genuine thumbnail geometry while allocating a canonical pseudo-spatial region to the abstract detail tokens.

Let the merged thumbnail representation form an $H_l\times W_l$ grid, such that $T_l=H_lW_l$. We arrange the $N_q$ detail tokens in raster order as a prefix panel with the same width $W_l$:
\begin{equation}
  H_d=\left\lceil\frac{N_q}{W_l}\right\rceil,\quad
  N_p=H_dW_l-N_q,\quad 0\leq N_p<W_l.
  \label{eq:prefix-grid}
\end{equation}
Only the unoccupied cells at the end of the final detail row are filled with $N_p$ shared null visual tokens $Z^p\in\mathbb{R}^{N_p\times d_m}$. The LLM-side visual sequence is then
\begin{equation}
  Z^*=[Z^d;Z^p;Z^l]
  \in\mathbb{R}^{(H_d+H_l)W_l\times d_m},
\end{equation}
which is the rasterization of a complete $(H_d+H_l)\times W_l$ rectangle: the detail panel occupies its first $H_d$ rows and the thumbnail occupies the remaining $H_l$ rows. Because $N_p<W_l$, compatibility with a rectangular grid costs fewer than one thumbnail row of additional context (See Figure~\ref{fig:architecture}).

We next assign $(\text{temporal},\text{height},\text{width})$ indices. The temporal coordinate is constant for a still image. For detail token $k$ and thumbnail token at row $i$ and column $j$, the spatial coordinates are
\[
P_k^d=\left(0,\left\lfloor\frac{k}{W_l}\right\rfloor,k\bmod W_l\right),
  \quad
  P_{i,j}^l=(0,H_d+i,j),
\]
The null cells take the unused coordinates in the last detail row. The page's start index subsequently shifts all coordinates in the multimodal sequence. The resulting $P^*=[P^d;P^p;P^l]$ is supplied to the Qwen3-VL LLM as its visual position indices. Thus, RoPE remains applied to the query and key projections inside each attention layer rather than directly transforming the fused embeddings. For layer $r$,
\begin{equation}
  \widehat{Q}_r=\operatorname{RoPE}(Q_r,P^*),\quad
  \widehat{K}_r=\operatorname{RoPE}(K_r,P^*).
  \label{eq:repos}
\end{equation}
We use $\widetilde{Z}=(Z^*,P^*)$ as shorthand for this position-indexed visual input.

\subsection{Extensibility and Architectural Advantages}

\paragraph{DeepStack Extension} 
DSE and DRFF are also applied to the intermediate visual layers to support advanced architectural techniques, e.g., DeepStack~\cite{DeepStack} used in Qwen3-VL. For every selected layer $k\in\mathcal{D}$, a layer-specific query extractor and thumbnail merger produce
\begin{align}
  Z_k^d &= E_k(H_k^h,H_k^l), &
  Z_k^l &= \operatorname{LN}(M_k^l(H_k^l)), \\
  Z_k^* &= [Z_k^d;Z_k^p;Z_k^l], &
  \widetilde{Z}_k &= (Z_k^*,P^*).
\end{align}
Here, $Z_k^p$ fills the same null cells as the final representation, so every DeepStack feature sequence has the same length, ordering, and visual-position mask. This extension preserves multi-depth visual injection: shallow layers contribute texture and glyph cues, while deeper layers provide layout and semantic evidence.
Compared to existing approaches, CoFE also preserves a compact yet coherent context, while introducing a modest computational cost over the backbone. Refer to the Efficiency Analysis section for detailed information.


\begin{figure*}[!ht]
\centering
\begin{subfigure}[b]{0.32\textwidth}
\centering
\includegraphics[width=\textwidth]{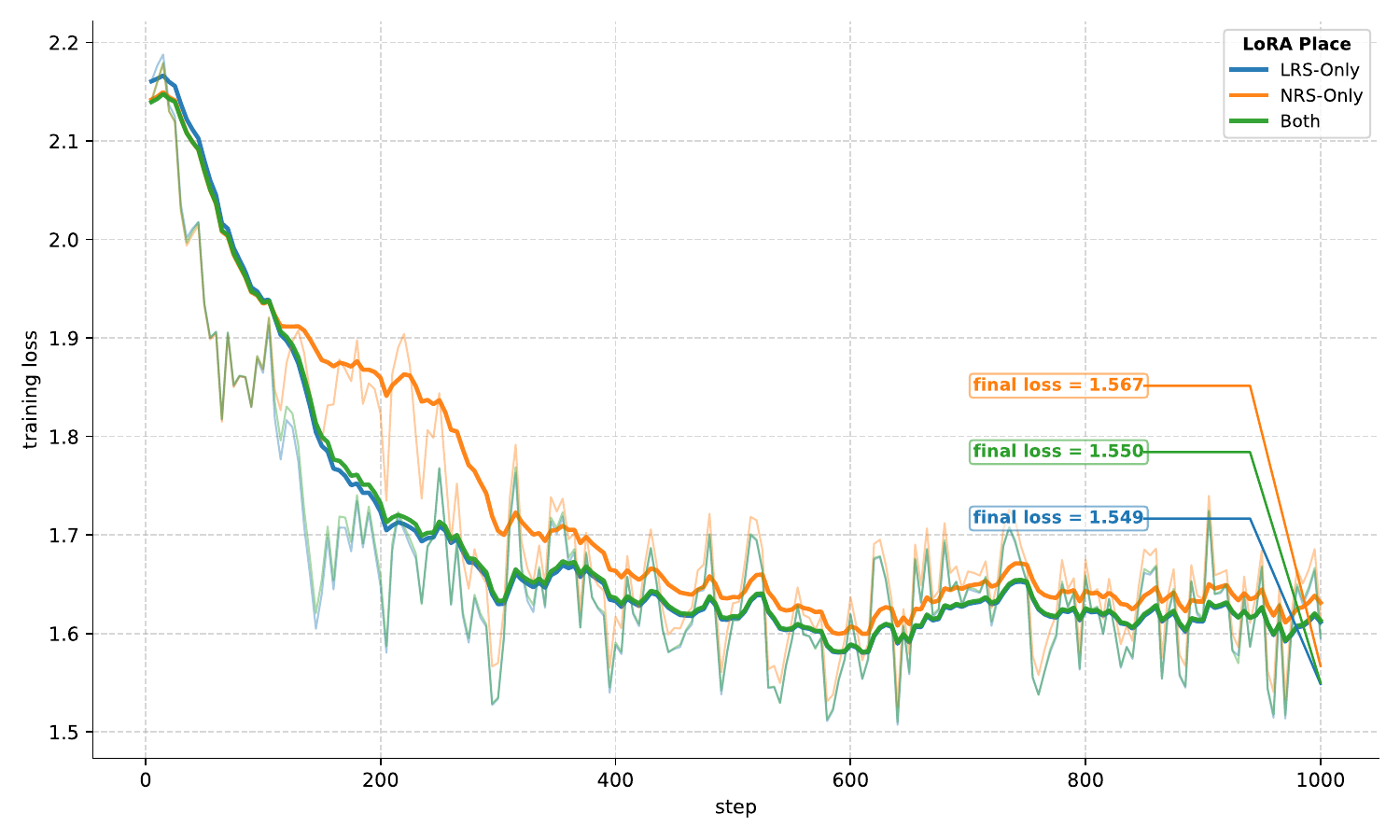} 
\caption{Ablation of LoRA placement in DSE.}
\label{fig:pa1}
\end{subfigure}
\hfill 
\begin{subfigure}[b]{0.32\textwidth}
\centering
\includegraphics[width=\textwidth]{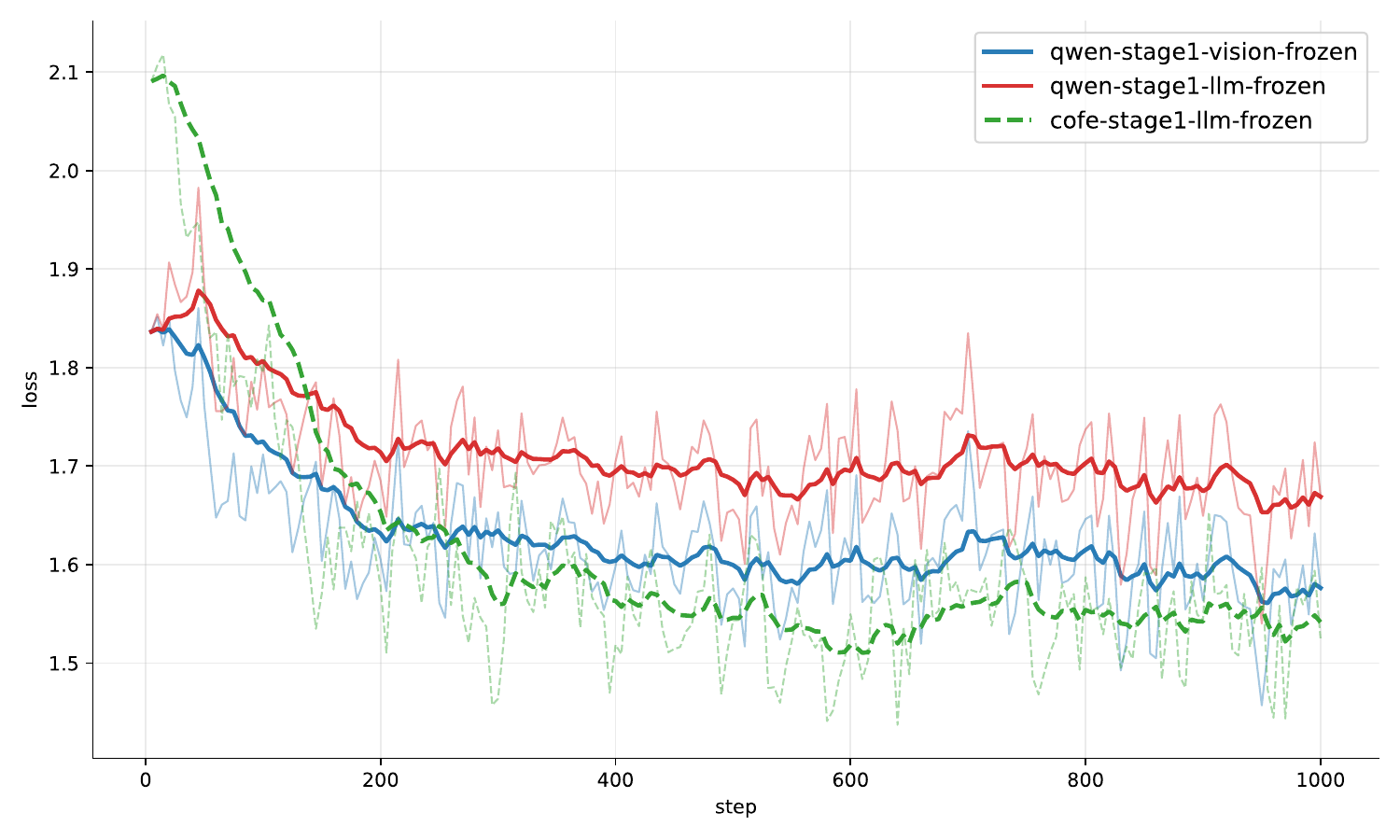} 
\caption{One-stage alignment on Low-DPI OCR.}
\label{fig:pa2}
\end{subfigure}
\hfill 
\begin{subfigure}[b]{0.32\textwidth}
\centering
\includegraphics[width=\textwidth]{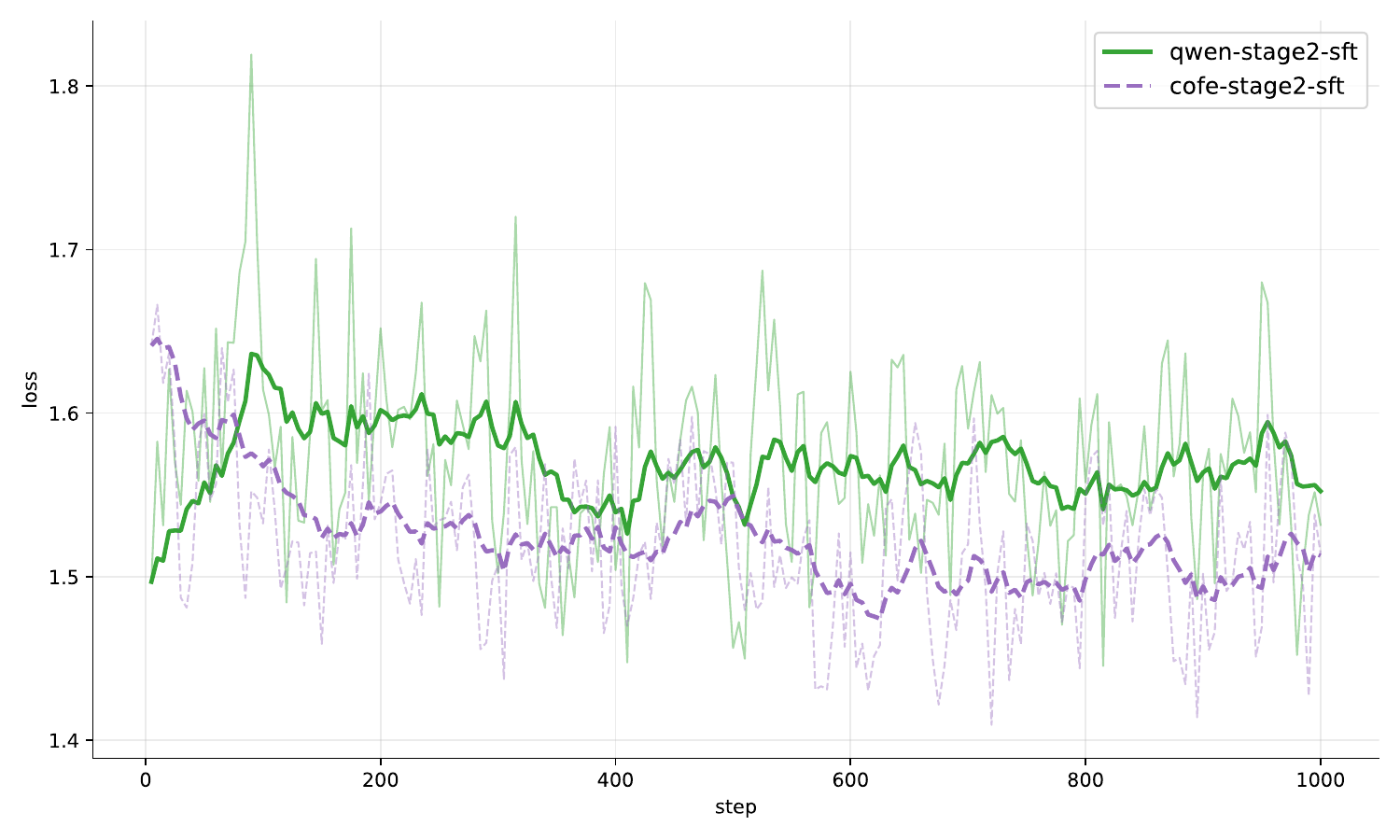} 
\caption{Stage-II alignment on Low-DPI OCR.}
\label{fig:pa3}
\end{subfigure}
\caption{OCR-alignment ablations that motivate the dual-stream encoder and two-stage training. (a) Adapting the thumbnail path achieves the best cost-effectiveness trade-off in CoFE, (b) CoFE is superior to direct one-stage low-resolution adaptation, and (c) CoFE retains a lower OCR loss after two-stage alignment.}
\label{fig:primary_ablation}
\end{figure*}

\section{Aligning and Fine-Tuning}

The newly added visual components and reconstructed position spaces change the feature space received by the LLM. We therefore train \method{} in two alignment stages and then apply RLVR. 

\subsection{Stage I: Information-Volume Scheduling OCR}

Stage I aligns the extended visual component with the frozen LLM through supervised training on OCR. We freeze the entire base model. Only resolution-conditioned LoRA and the newly introduced query extractors, gates, and output projections are trained. This isolation preserves the base MLLM and forces the added modules to produce visual embeddings that the pretrained LLM can interpret.

Page count alone does not measure OCR difficulty: a sparse slide and a dense newspaper page contain very different information. To prepare the model for long-document processing, we schedule training examples by information volume,
\begin{equation}
  v(x)=n_x \cdot a_x \cdot \rho_x,
\end{equation}
where $n_x$ is the number of pages, $a_x$ is normalized page extent in inches, and $\rho_x$ is the estimated text tokens per inch. Training proceeds from low to high $v(x)$, gradually increasing density and document length. The maximum context is 32,768 tokens, and the maximum response length is 8,192 tokens. MinerU2.5-pro~\cite{mineru} is used for data annotation.

\paragraph{Discussion: Why Dual-Stream Visual Alignment?}
We conducted preliminary ablations to distinguish the benefit of \method{} from that of simply adapting a model to low-resolution images. 
First, we varied the placement of the resolution-conditioned LoRA in DSE: adapting only the low-resolution stream (the default), adapting only the high-resolution stream while leaving the original visual component to encode the thumbnail, or independently adapting both streams. As demonstrated in Figure~\ref{fig:pa1}, both the default low-resolution-only configuration and the two-stream adaptation reach lower converged OCR losses than high-resolution-only adaptation. 
This result supports the intended division of labor: the pretrained native visual path already provides a strong representation of high resolutions, whereas the distribution shift induced by a thumbnail must be explicitly aligned. We therefore retain the low-resolution-only configuration as the default because it preserves the native path exactly while matching the favorable convergence behavior of the more heavily adapted alternative.

We next compare \method{} with the most direct low-context baseline: rendering every page at 40 DPI and using SFT to force Qwen3-VL to recognize the thumbnail. 
Under \textit{one-stage training}, we evaluate (i) a frozen visual component with an adapted LLM, (ii) a frozen LLM with an adapted visual component, and (iii) \method{} with its low-resolution LoRA branch enabled. Figure~\ref{fig:pa2} shows that \method{} attains a slightly lower supervision loss than the LLM-only adaptation of Qwen3-VL. 
Under a \textit{two-stage protocol}, we first align the visual component with a frozen LLM and then freeze the aligned visual component while adapting the LLM. In Figure~\ref{fig:pa3}, both models reduce loss against one-stage training; additionally, a lower loss curve for \method{} than for the corresponding Qwen3-VL pipeline. These contrasts indicate that \textbf{low-resolution reading is a structural limitation rather than merely an optimization deficiency}: SFT on a single stream cannot recover visual evidence that was lost during low-DPI rendering. By retaining native-resolution evidence and selectively transferring the details absent from the thumbnail, DSE provides the missing visual information. The two-stage schedule first aligns this information with the pretrained LLM interface and then adapts LLM-side decoding to the new representation.


\begin{figure}[!t]
\centering
\includegraphics[width=\linewidth]{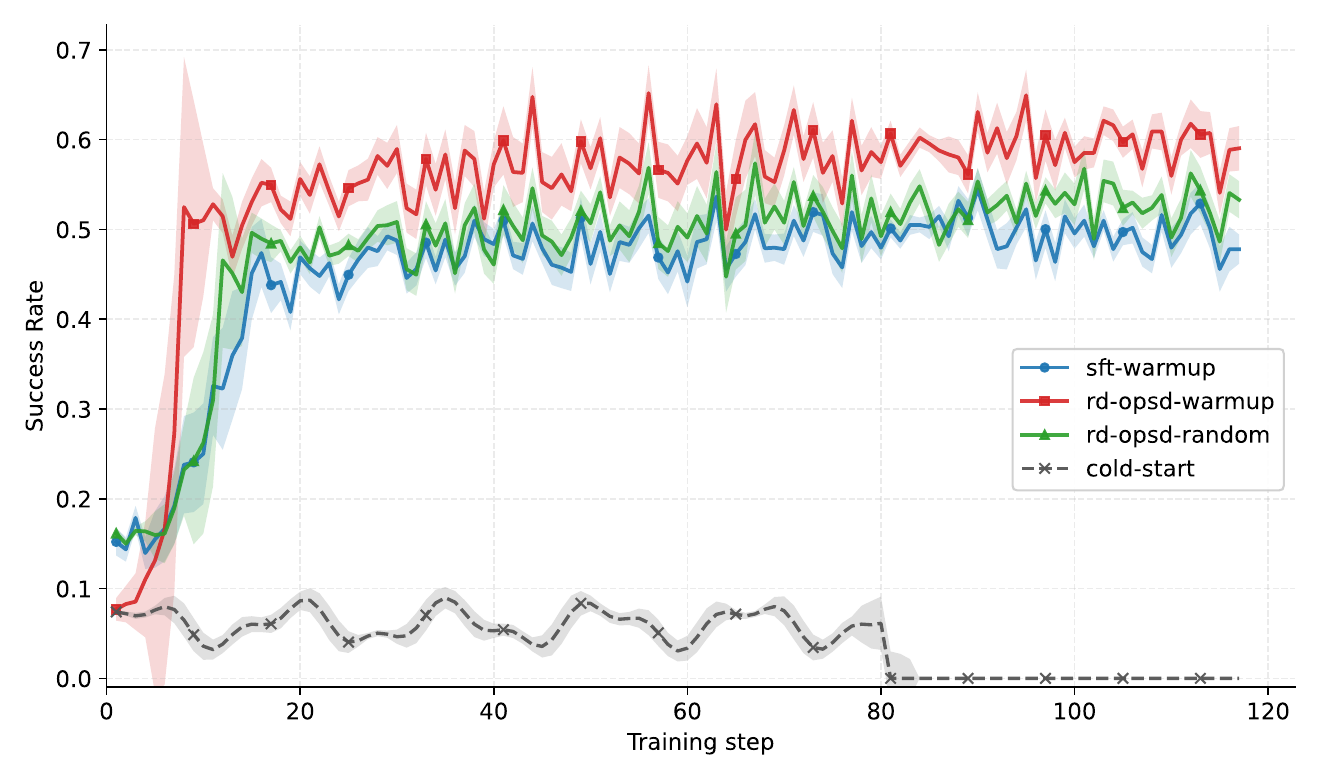}
\caption{Training dynamics of RLVR with varying startup.}
\label{fig:ablation_rl}
\end{figure}

\subsection{Stage II: Resolution-Differential OPSD}

After Stage I, the integral visual components have aligned towards the LLM input space, but their fused semantics and manually reconstructed positions still differ from the original Qwen3-VL representation. Stage II freezes the complete \method{} visual component and fine-tunes only the LLM through Resolution-Differential On-policy Self-Distillation (RD-OPSD). Like conventional OPSD paradigms, both the teacher $\pi_T$ and student $\pi_S$ are instantiated by the identical model aligned in Stage I. The teacher receives native pages rendered in high-DPI through the original Qwen3-VL visual path\footnote{The teacher model is identical to the base Qwen3-VL since no newly trained modules participate in the forward pass.}, while the student receives compact differential-resolution encoding sequences. We minimize $\mathcal{L}_{\mathrm{rd-opsd}}$ on student-completed prefixes:
%
{\small\[
\mathbb{E}_{\hat{y} \sim \mathcal{Y}}\Big[
  \frac{1}{|\hat{y}|}\sum_t
  \operatorname{KL}\big(
  \pi_T(\cdot\mid I^h,q,\hat{y}_{<t}) \,\|\,
  \pi_S(\cdot\mid\widetilde{Z},q,\hat{y}_{<t})
  \big)\Big],
\]}
where $\mathcal{Y}$ are our selected synthetic prefixes (detailed in the next two paragraphs). 
During training, we mediate on-policy distillation with a short-term supervised warm-up. 15\% of each training mixture consists of OCR data to retain pixel-level recognition; these examples remain MinerU-annotated and do not require online student rollouts.



\paragraph{Data Synthesizing} 
We employ a strong instruction-follow model, Qwen3-VL-235B, to read pages and synthesize questions along four orthogonal dimensions: \textbf{task types} (recognition/reasoning), \textbf{input modality} (single-/cross-modal evidence), \textbf{input scope} (single-/cross-document evidence), and \textbf{question format} (open-ended/multiple-choice questions). 

\paragraph{Data Filtering} 
Given that the goal of RD-OPSD is to align the student on definition-sensitive cases, where the model's distribution shifts significantly when compressing the input from native to differential-resolutions rendering. Additionally, we avoid probing the gold answer for questions to scale training to rich, annotation-free synthetic data.
For question $q$, the teacher generates $y^*$ from $I^h$. We evaluate the token-level perplexity of $y^*$ under both resolutions:
\begin{equation}
\label{eq:filtering}
  \Delta_{\mathrm{ppl}}(q)=
  \operatorname{PPL}(y^*\mid I^l,q)-
  \operatorname{PPL}(y^*\mid I^h,q).
\end{equation}
Only questions with $\Delta_{\mathrm{ppl}}(q)>\tau$ are retained. A large gap means the teacher's answer is well supported by the high-DPI page but difficult to derive from the thumbnail, precisely identifying the information that DRFF recovers.



\subsection{Reinforcement Learning with Verifiable Rewards}

Native-resolution encoding makes RL on document pages prohibitively expensive because of the long visual context. By compressing this budget, \method{} makes RLVR implementable. Continuing from the Stage II checkpoint, we train on questions with verifiable answers, including OCR, multiple-choice, extractive, arithmetic, table, and chart tasks. The verifier supplies rule-based rewards, and GRPO is used to optimize the LLM while the visual component remains frozen. Appendices B and C report detailed data and training recipe.

\begin{table*}[!t]
\centering
\resizebox{\textwidth}{!}{%
\begin{tabular}{lrrrrrrrrrrrr}
\toprule
\textbf{Models} & \textbf{Size} & \textbf{Token} & \textbf{DocVQA} & \textbf{InfoVQA} & \textbf{VisualMRC} & \textbf{DeepForm} & \textbf{KLC} & \textbf{WTQ} & \textbf{TabFact} & \textbf{ChartQA} & \textbf{TextVQA} & \textbf{TextCaps} \\
\midrule
UReader~\cite{ye2023ureader} & 7B & 841 & 65.4 & 42.2 & 221.7 & 49.5 & 32.8 & 29.4 & 67.6 & 59.3 & 57.6 & 118.4 \\
Monkey~\cite{li2024monkey} & 9.8B & 1280 & 66.5 & 36.1 & -- & 40.6 & 32.8 & 25.3 & -- & 65.1 & 67.6 & 93.2 \\
Donut~\cite{kim2022ocrfree} & 143M & 19,200 & 67.5 & 11.6 & 93.91 & 61.6 & 30.0 & 18.8 & 54.6 & 41.8 & 43.5 & 74.4 \\
Pix2Struct-Large~\cite{lee2023pix2struct} & 1.3B & 2,048 & 76.6 & 40.0 & -- & -- & -- & -- & -- & 58.6 & -- & 95.5 \\
CogAgent~\cite{hong2024cogagent} & 17.3B & 6,400 & 81.6 & 44.5 & -- & -- & -- & -- & -- & 68.4 & 76.1 & -- \\
TextMonkey~\cite{liu2026textmonkey} & 9B & 768 & 73.0 & 28.6 & -- & 59.7 & 37.8 & 31.9 & -- & 66.9 & 65.9 & -- \\
\rowcolor{gray!15} DocLayLLM$^{\dagger}$~\cite{liao2024doclayllm} & 8B & --- & 86.5 & 58.4 & \textbf{327.9} & \underline{77.1} & 40.7 & \textbf{58.6} & \underline{83.4} & -- & -- & -- \\
HVFA~\cite{park2024hvfa} & 7.2B & $\sim$672 & 72.7 & 45.9 & 226.4 & 53.0 & 36.7 & 34.5 & 68.2 & 63.3 & 59.2 & 123.1 \\
mPLUG-DocOwl1.5~\cite{hu2024mplugdocowl15} & 8B & 1,698 & 82.2 & 50.7 & 246.4 & 68.8 & 38.7 & 40.6 & 80.4 & 70.5 & 68.8 & 132.0 \\
mPLUG-DocOwl2~\cite{hu2025mplugdocowl2} & 8B & \underline{324} & 80.7 & 46.4 & 217.4 & 66.8 & 37.5 & 36.5 & 78.2 & 70.0 & 66.7 & 131.8 \\
\midrule
Qwen3-VL$^{72\ dpi}$~\cite{qwen2025qwen3vl} & 8B & 456 & 65.1 & 35.4 & 212.5$^{\ddag}$ & 47.6$^{\ddag}$ & 31.2$^{\ddag}$ & 28.7$^{\ddag}$ & 62.4$^{\ddag}$ & 65.7 & 63.8 & 105.8$^{\ddag}$ \\
Qwen3-VL$^{120\ dpi}$~\cite{qwen2025qwen3vl} & 8B & 1,312 & \textbf{92.3}$^{\ddag}$ & \textbf{78.9}$^{\ddag}$ & \underline{310.2}$^{\ddag}$ & 75.8$^{\ddag}$ & \underline{41.5}$^{\ddag}$ & 52.4$^{\ddag}$ & 81.2$^{\ddag}$ & \underline{81.6}$^{\ddag}$ & \underline{78.5}$^{\ddag}$ & \underline{136.2}$^{\ddag}$ \\
\rowcolor{blue!8} \method{} & 8B$_\texttt{(+211M)}$ & \textbf{282} & 87.8 & 68.2 & 285.4 & 72.0 & 40.2 & 46.5 & 79.5 & 76.2 & 75.4 & 132.5 \\
\rowcolor{blue!12} \method{} \textit{w/} RLVR  & 8B$_\texttt{(+211M)}$ & \textbf{282} & \underline{89.6} & \underline{72.5} & 305.6 & \textbf{79.5} & \textbf{43.8} & \underline{56.8} & \textbf{84.0} & \textbf{84.8} & \textbf{82.1} & \textbf{141.5} \\
\bottomrule
\end{tabular}
}
\caption{
Evaluation results on VDU benchmarks. Higher is better. \dag: OCR-dependent method.
Results with $^{\ddag}$ are from our implementation; otherwise, they are reported in references \cite{hu2024mplugdocowl15} and \cite{hu2025mplugdocowl2}.
The best results are in \textbf{bold}, and the second best are \underline{underlined}.
}
\label{tab:main}
\end{table*}

\begin{table*}[!t]
\centering
\resizebox{\textwidth}{!}{%
\begin{tabular}{l cccccc cccccc}
\toprule
\multirow{2.5}{*}{\textbf{Models}} & \multicolumn{6}{c}{\textbf{LongBench}} & \multicolumn{6}{c}{\textbf{LooGLE}} \\
\cmidrule(lr){2-7} \cmidrule(lr){8-13}
 & \textbf{Single-Doc QA} & \textbf{Multi-Doc QA} & \textbf{Summarization} & \textbf{Few-shot} & \textbf{Synthetic} & \textbf{Avg.} & \textbf{Law} & \textbf{Finance} & \textbf{Game} & \textbf{Code} & \textbf{Avg.} & \textbf{Overflow (\%)} \\
\midrule
\rowcolor{gray!25}
\multicolumn{13}{c}{\textbf{Text-based Models (Text Input)}} \\
\midrule
GPT-4.1~\cite{openai2025gpt41} & \textbf{50.62} & 55.86 & \underline{23.80} & \textbf{65.40} & \textbf{75.50} & \textbf{54.24} & \textbf{76.60} & \textbf{70.75} & \textbf{51.09} & \textbf{44.59} & \textbf{60.76} & -- \\
LLaMA-3.1-8B-Instruct~\cite{grattafiori2024llama3herd} & \underline{47.02} & 42.23 & \textbf{24.02} & 29.00 & 56.28 & 39.71 & 19.24 & 35.00 & 17.62 & \underline{26.26} & 24.53 & -- \\
Qwen2.5-7B-Instruct-1M~\cite{yang2025qwen25_1m} & 46.88 & 39.45 & 21.54 & 53.54 & 67.33 & 45.75 & 19.20 & \underline{42.25} & \underline{35.78} & 21.45 & 29.67 & -- \\
Qwen3-8B~\cite{yang2025qwen3} & 45.39 & 50.49 & 19.27 & 59.24 & 70.02 & 48.88 & 17.44$^{\ddagger}$ & 17.75$^{\ddagger}$ & 28.12$^{\ddagger}$ & 23.06$^{\ddagger}$ & 21.59$^{\ddagger}$ & 17.87$^{\ddagger}$ \\
GLM-4-9B-Chat-1M~\cite{glm2024chatglm} & 46.63 & 44.32 & 22.64 & 58.77 & 67.30 & 47.93 & \underline{28.22} & 30.25 & 30.50 & 23.65 & 28.16 & -- \\
\midrule
\rowcolor{gray!25}
\multicolumn{13}{c}{\textbf{Visual-based Models (Image Input)}} \\
\midrule
Glyph~\cite{cheng2026glyph} & 38.05 & 55.61 & 19.81 & 62.02 & 73.01 & 49.70 & 19.93$^{\ddagger}$ & 22.50$^{\ddagger}$ & 30.59$^{\ddagger}$ & 21.14$^{\ddagger}$ & 23.54$^{\ddagger}$ & 2.12$^{\ddagger}$ \\
Qwen3-VL-8B~$^{72\ dpi}$\cite{qwen2025qwen3vl} & 45.09$^{\ddagger}$ & 51.95$^{\ddagger}$ & 18.76$^{\ddagger}$ & 55.39$^{\ddagger}$ & 67.75$^{\ddagger}$ & 47.79$^{\ddagger}$ & 22.30$^{\ddagger}$ & 17.00$^{\ddagger}$ & 26.34$^{\ddagger}$ & 17.80$^{\ddagger}$ & 20.86$^{\ddagger}$ & -- \\
Qwen3-VL-8B~$^{120\ dpi}$\cite{qwen2025qwen3vl} & 43.52$^{\ddagger}$ & 52.23$^{\ddagger}$ & 18.76$^{\ddagger}$ & \underline{69.50}$^{\ddagger}$ & 69.00$^{\ddagger}$ & 50.60$^{\ddagger}$ & 10.88$^{\ddagger}$ & 6.90$^{\ddagger}$ & 3.26$^{\ddagger}$ & 21.88$^{\ddagger}$ & 10.73$^{\ddagger}$ & 61.38$^{\ddagger}$ \\
\rowcolor{blue!8} CoFE-8B & 46.20 & 53.80 & 20.15 & 64.50 & 71.20 & 51.17$_{(\uparrow 3.38)}$ & 21.50 & 24.80 & 31.20 & 22.60 & 25.02$_{(\uparrow 4.16)}$ & -- \\
\rowcolor{blue!12} CoFE-8B \textit{w/} RLVR & 48.15 & \textbf{56.40} & 22.30 & 68.10 & \underline{74.80} & \underline{53.95}$_{(\uparrow 6.16)}$ & 26.40 & 32.50 & 38.60 & 25.90 & \underline{30.85}$_{(\uparrow 9.99)}$ & -- \\
\bottomrule
\end{tabular}%
}
\caption{
Evaluation results on long-context benchmarks. Results with $^{\ddag}$ are from our implementation; otherwise, LongBench results are reported in \cite{bai-etal-2025-longbench}, while LooGLE results are reported in \cite{he2025looglev2llmsready}.
}
\label{tab:longbench_looglev2}
\end{table*}

\section{Experiments}


\subsection{Implementation Details}
We implement \method{} on Qwen3-VL-8B and set the number of learnable queries $N_q=128$. The resolution-conditioned LoRA modules use rank $r=16$ and scaling factor $\alpha=32$. All experiments are conducted on 8$\times$ NVIDIA A800 GPUs. Stage-specific data recipes, training strategies, and the remaining hyperparameters are reported in Appendices B and C.

\subsection{Main Results}

\paragraph{VDU evaluations.}
Table~\ref{tab:main} compares \method{} with mainstream VDU models and MLLMs. After RLVR, \method{} establishes the best result on six of the ten benchmarks. In particular, RLVR consistently improves the RD-OPSD checkpoint, with pronounced gains on reasoning-intensive tasks such as VisualMRC, DeepForm, WTQ, ChartQA, and TextVQA. Compared with mPLUG-DocOwl2, \method{} with RLVR improves all ten task scores and yields the 13\% aggregate gain highlighted in our main claim.
Crucially, \method{} uses only 285 visual tokens per page, compared with 1,312 for Qwen3-VL at 120 DPI, corresponding to a $4.60\times$ shorter context (a 78.3\% reduction). Despite this compact representation, it outperforms the native-resolution Qwen3-VL baseline on seven benchmarks. It also uses 12.0\% fewer tokens than mPLUG-DocOwl2 (285 vs. 324), while improving every reported task. These results show that coarse-plus-fine encoding moves the accuracy--context frontier rather than merely trading accuracy for compression.

\paragraph{Long-context evaluations.}
In Table~\ref{tab:longbench_looglev2}, \method{} trained with RLVR reaches 53.95 on LongBench, only 0.29 points below GPT-4.1 and the strongest result among the compared open models. It also obtains 30.85 on LooGLE, outperforming the best compared open text model by 1.18 points. 
The advantage is enlarged when the native-resolution baseline is forced to process long visual sequences. Qwen3-VL with 120-DPI input overflows on 61.38\% of LooGLE examples and obtains only 10.73, whereas \method{} has zero overflow and improves the score to 30.85. The text-only Qwen3-8B also overflows on 17.87\% of examples. 
In contrast, \method{} preserves access to the complete document by representing each page with a compact visual prefix, preventing the input from consuming the model's context window.

\subsection{Ablation Study}

We assess the contribution of Stage-II alignment through downstream RLVR success-rate dynamics in Figure~\ref{fig:ablation_rl}. 
Under the same training setup, our \texttt{rd-opsd-warmup} is compared with SFT on the same filtered data (\texttt{sft-warmup}), RD-OPSD on randomly sampled synthetic data (\texttt{rd-opsd-random}), and direct RLVR after OCR alignment (\texttt{cold-start}). 
The cold-start model remains at a low reward and eventually collapses to zero, indicating that OCR alignment alone does not place the policy in a region from which RLVR can learn reliably. All three Stage-II variants avoid this failure, but their asymptotic behavior differs. Our default RD-OPSD warm-up rises rapidly and remains the strongest curve throughout most of training. Replacing the objective with SFT yields a consistently lower success rate despite using the same examples, showing that supervision on static target sequences does not align the model as effectively with the prefixes encountered during RLVR. Randomly selecting the same number of RD-OPSD examples is also inferior to resolution-differential selection. Together, these controls establish both the necessity of Stage-II alignment and the complementary roles of on-policy self-distillation and resolution-sensitive data filtering.

\subsection{Efficiency Analysis}

\begin{figure}[!t]
\centering
\includegraphics[width=\linewidth]{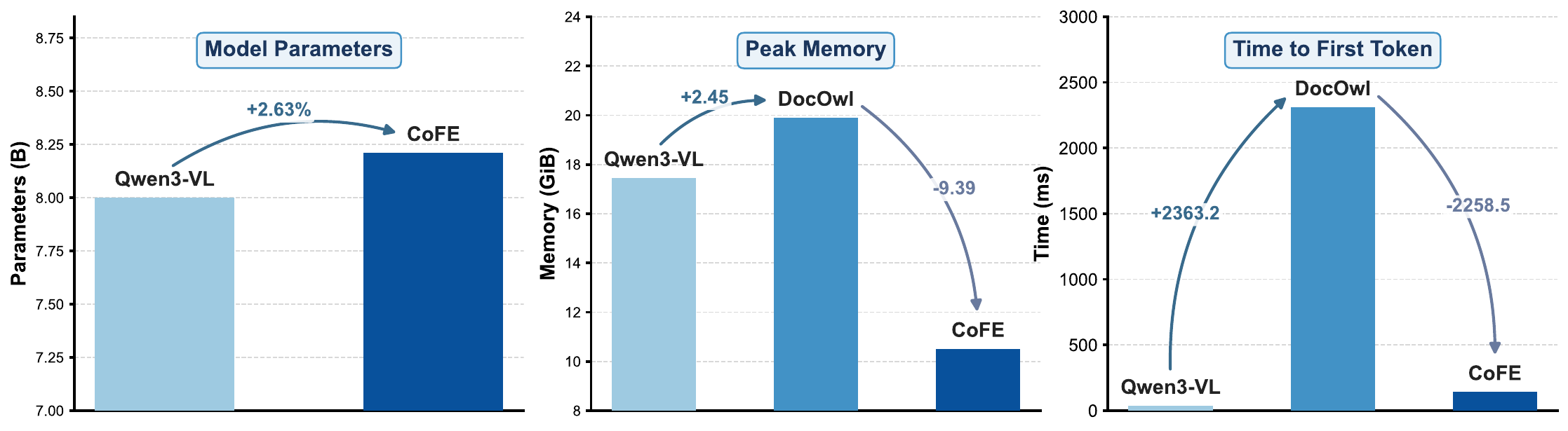}
\caption{Efficiency analyses among CoFE and baselines.}
\label{fig:efficiency}
\end{figure}

\method{} processes both a native-resolution image and a thumbnail, leading to more work at the visual front end than the Qwen3-VL baseline. Its intended efficiency advantage instead comes from preventing native-resolution patch tokens from entering the LLM. We quantify this trade-off by comparing it with Qwen3-VL-8B and mPLUG-DocOwl1.5 on PDFs with $p\in\{10,20,50,100\}$ pages. Figure~\ref{fig:efficiency} reports the 50-page setting, while the remaining page counts are deferred to the supplementary material, Appendix D.

Compared to Qwen3-VL, \method{} adds only 211M parameters, an overhead of 2.63\%, while reducing peak prefilling memory from 17.45 to 10.51 GiB (39.8\%$\downarrow$). It also reduces the 19.90 GiB of DocOwl1.5 by 47.2\%. 
This saving compromises a latency trade-off. Qwen3-VL has a TTFT of 36.8 ms, whereas the dual-branch ViT raises \method{}'s TTFT to 141.5 ms ($3.85\times$). Nevertheless, \method{} remains substantially faster than DocOwl1.5, whose TTFT is 2,400.0 ms - \method{} reduces this delay by 2,258.5 ms ($16.96\times$). Thus, \method{} does not claim a cheaper visual encoder than the single-stream baseline. Its advantage is a small parameter increase and moderate visual-side latency in exchange for a much shorter LLM context, markedly lower prefilling memory, and substantially better latency than the competing compact-document model.

\section{Conclusion}

This work focuses on a central conflict in VDU: non-native-resolution encoding derives compact context by sacrificing definition, whereas native-resolution encoding preserves the details that contribute to performance but results in context overhead. 
\method{} addresses this by implementing coarse-plus-fine differential-resolution encoding in existing MLLMs. 
With lightweight architectural augmentation and gradual supervision-alleviating training, \method{} preserves the integral view of input pages, reduces $\sim 5\times$ context, and substantially enhances the base model on diverse VDU tasks. 

\bibliography{references}

\clearpage
\appendix
\twocolumn[
  \begin{center}
    {\LARGE\bfseries Supplementary Material}
  \end{center}
  \vspace{1.2em}
]

\section{A Benchmarks}\label{app:datasets}

We evaluate \method{} on a total of twelve benchmarks: ten visual document understanding (VDU) benchmarks spanning document, infographic, form, table, chart, scene-text, and image-captioning understanding, and two long-context benchmarks that measure reading comprehension and reasoning over multi-page or long-form text. Each benchmark is described below with its task definition, image source, and the official metric used in the main paper.

\subsection{Visual Document Understanding Benchmarks}\label{app:vdu-benchmarks}

The ten VDU benchmarks are summarised in Table~\ref{tab:vdu-summary}. We report the official metric of each benchmark and therefore do not average raw values across columns with different metric scales.

\begin{table}[h]
  \centering
  \caption{Summary of the ten VDU evaluation benchmarks. ``Splits'' reports the number of evaluation instances in the official split used in the main paper; ``Metric'' is the official scoring rule used in the main paper.}
  \label{tab:vdu-summary}
  \resizebox{\linewidth}{!}{%
  \begin{tabular}{lllrl}
    \toprule
    \textbf{Domain} & \textbf{Benchmark} & \textbf{Source} & \textbf{Splits} & \textbf{Metric} \\
    \midrule
    Document & DocVQA~\cite{mathew2021docvqa} & Industry documents & 5,349 & ANLS \\
    Document & InfoVQA~\cite{mathew2022infographicvqa} & Infographics & 2,801 & ANLS \\
    Webpage & VisualMRC~\cite{tanaka2021visualmrc} & Web screenshots & 10,196 & ROUGE-L / Num. \\
    Form & DeepForm~\cite{svetlichnaya2020deepform} & Synthetic forms & 5,500 & F1 / Num. \\
    Form & KLC~\cite{stanislawek2021kleister} & Charity filings & 1,041 & F1 \\
    Table & WTQ~\cite{pasupat2015wtq} & Wikipedia tables & 4,344 & Accuracy \\
    Table & TabFact~\cite{chen2020tabfact} & Wikipedia tables & 2,024 & Accuracy \\
    Chart & ChartQA~\cite{masry2022chartqa} & Real / synthetic charts & 1,250 & Accuracy \\
    Scene text & TextVQA~\cite{singh2019textvqa} & Natural images & 3,166 & Accuracy \\
    Caption & TextCaps~\cite{sidorov2020textcaps} & Natural images & 3,166 & CIDEr \\
    \bottomrule
  \end{tabular}}
\end{table}

\paragraph{DocVQA.} DocVQA~\cite{mathew2021docvqa} is a single-page document question answering dataset built from the \emph{USTR Annual Reports} collection of industry documents. Each document image is paired with questions and answers that require extracting text, locating fields, or summarising visible content. The official metric is the Average Normalised Levenshtein Similarity (ANLS), which rewards partial credit for close but imperfect string matches. We use the validation split when the test split is hidden and the test split otherwise.

\paragraph{InfographicVQA (InfoVQA).} InfographicVQA~\cite{mathew2022infographicvqa} extends the DocVQA task to infographic images that combine textual, numeric, and visual elements such as icons, charts, and decorative graphics. The questions emphasise cross-modal reasoning because the relevant information is often distributed across multiple visual elements. We use the official ANLS metric and the validation split for local evaluation.

\paragraph{VisualMRC.} VisualMRC~\cite{tanaka2021visualmrc} is a machine reading comprehension benchmark whose inputs are screenshots collected from 35 different websites. Compared with scanned documents, webpage screenshots contain richer visual chrome, advertising panels, and heterogeneous layouts, and the questions often require combining cues from multiple regions. The official metric aggregates ROUGE-L and an exact-match reward across numerical and categorical questions; we report the combined score in the main paper.

\paragraph{DeepForm.} DeepForm~\cite{svetlichnaya2020deepform} targets key information extraction from long structured forms that contain a mixture of typed, handwritten, and printed fields. Following \citet{hu2024mplugdocowl15}, we adopt the public release, treat each form as a single image, and report the official F1 over the extracted key--value pairs.

\paragraph{Kleister Charity (KLC).} KLC~\cite{stanislawek2021kleister} is one of the two datasets released under the Kleister umbrella and consists of charity annual filings that span dozens of pages with nested tables, footnotes, and varied typography. Following DUE-Benchmark conventions, we extract answers from the filing by aligning key--value pairs to their textual positions and score with the official token-level F1.

\paragraph{WikiTableQuestions (WTQ).} WTQ~\cite{pasupat2015wtq} collects compositional questions over semi-structured Wikipedia tables. Each question requires one or more table lookups, comparisons, or simple aggregations. Following \citet{hu2024mplugdocowl15}, we render the table cell text onto the corresponding cells of a rendered table image, feed the rendered image to \method{}, and score with the official denotation accuracy.

\paragraph{TabFact.} TabFact~\cite{chen2020tabfact} re-purposes Wikipedia tables for fact verification. Each statement is either entailed or refuted by the table content, and the model must classify the statement after reading the rendered table image. We use the official accuracy on the test split.

\paragraph{ChartQA.} ChartQA~\cite{masry2022chartqa} contains questions about bar, line, and pie charts that originate from real-world sources (e.g., financial reports and Statista) and from synthetic generators. We adopt the official accuracy metric and concatenate the \texttt{human} and \texttt{augmented} splits at evaluation time, following the standard protocol.

\paragraph{TextVQA.} TextVQA~\cite{singh2019textvqa} focuses on reading scene text in natural images and answering questions that require combining OCR evidence with general visual recognition. The official metric is classification accuracy over a fixed answer vocabulary; we use the validation split for in-house evaluation and the test split otherwise.

\paragraph{TextCaps.} TextCaps~\cite{sidorov2020textcaps} is an image captioning benchmark in which every caption must mention and contextualise the text rendered in the image. We feed the question \emph{``What is the text in the image? Please describe the image.''} to the model and score the generated caption with CIDEr, following \citet{hu2024mplugdocowl15,hu2025mplugdocowl2}.

\subsection{Long-Context Benchmarks}\label{app:long-benchmarks}

To measure reading comprehension and reasoning over long documents, we additionally evaluate on LongBench~\cite{bai2023longbench} and LooGLE~\cite{li2023loogle}. Both benchmarks provide long inputs that exceed the native context window of vanilla Qwen3-VL at high rendering DPI and therefore stress the compact-context behaviour of \method{}. We follow the official category-level aggregation for both benchmarks and additionally report the proportion of evaluation examples that overflow the model's context window in the main paper.

\paragraph{LongBench.} LongBench~\cite{bai2023longbench} is a bilingual (Chinese and English) multi-task benchmark that aggregates 21 datasets across six categories: single-document question answering, multi-document question answering, summarisation, few-shot learning, code completion, and synthetic long-context tasks. We adopt the English subset, restrict ourselves to single- and multi-document QA plus summarisation, and follow the official category-level averaging protocol.

\paragraph{LooGLE.} LooGLE~\cite{li2023loogle} is designed to test whether long-context language models can \emph{actually} use long inputs. It consists of documents of 10{,}000--200{,}000 tokens collected from arXiv, judicial records, movie scripts, and books, with question types spanning comprehension, computation, timeline reordering, and information aggregation. We follow the official short- and long-dependency task splits and use the official accuracy metric.

\section{B Training Corpus}\label{app:training-corpus}

This section details the corpora used in the three training stages of \method{}: Stage~I (OCR alignment), Stage~II (synthesised RD-OPSD), and Stage~III (RLVR with verifiable rewards). Each stage accesses only a subset of the underlying documents, and the corpora are constructed by three independent pipelines with different goals and different quality controls.

At the bottom of the pipeline sits a 52{,}723-document raw collection, partitioned by language (49.5\% Chinese, 44.8\% English, 5.7\% mixed) and by nine document genres (academic literature, slides, research reports, textbooks, exam papers, magazines, books, handwritten notes, newspapers). This raw collection feeds every stage:

\begin{itemize}
  \item \textbf{Stage~I} renders each document at 120~DPI and 40~DPI and supervises OCR alignment on the resulting pairs.
  \item \textbf{Stage~II} synthesises 163{,}626 questions over the 52{,}723 documents using the four-dimensional annotation plan (task / cross-modal / cross-document / response form) and the LLM prompt reported below in Figure~\ref{fig:combined-prompt-autonomous}.
  \item \textbf{Stage~III} pools the Stage-II synthesised set with the \emph{verifiable} subsets of the ten VDU benchmarks, runs the three-layer filtering funnel described below, and trains the policy with rule-based rewards.
\end{itemize}

Because Stage~III is the only stage that touches RL, it is also the only stage whose data volume is bounded by what on-policy rollouts can afford. We therefore run a \emph{verifiable $\to$ dedup + quota $\to$ resolution-differential} funnel before the policy sees any of the candidates. The funnel and its retain rates are summarised in Table~\ref{tab:rlvr-funnel}; the per-stage description below explains where each filtered corpus is consumed.

\subsection{Stage-I OCR Corpus}

Stage~I aligns the augmented visual component with the frozen LLM through supervised OCR. The corpus contains 26{,}091 Chinese, 23{,}620 English, and 3{,}012 mixed-language documents across academic literature (11{,}266), books (7{,}358), exam papers (6{,}396), newspapers (5{,}249), textbooks (5{,}022), handwritten notes (4{,}908), research reports (4{,}807), slides (4{,}240), and magazines (3{,}477). The marginals of the information-volume curriculum are 62\% recognition and 38\% reasoning, 30\% cross-modal and 70\% single-modal, 12\% cross-document and 88\% single-document, and 42\% multiple-choice and 58\% open-ended. Each document is rendered at 120~DPI to match the native-resolution stream and at 40~DPI to match the thumbnail stream.

\subsubsection{Language Distribution}\label{app:lang-dist}

\begin{figure*}[h]
  \centering
  \includegraphics[width=\linewidth]{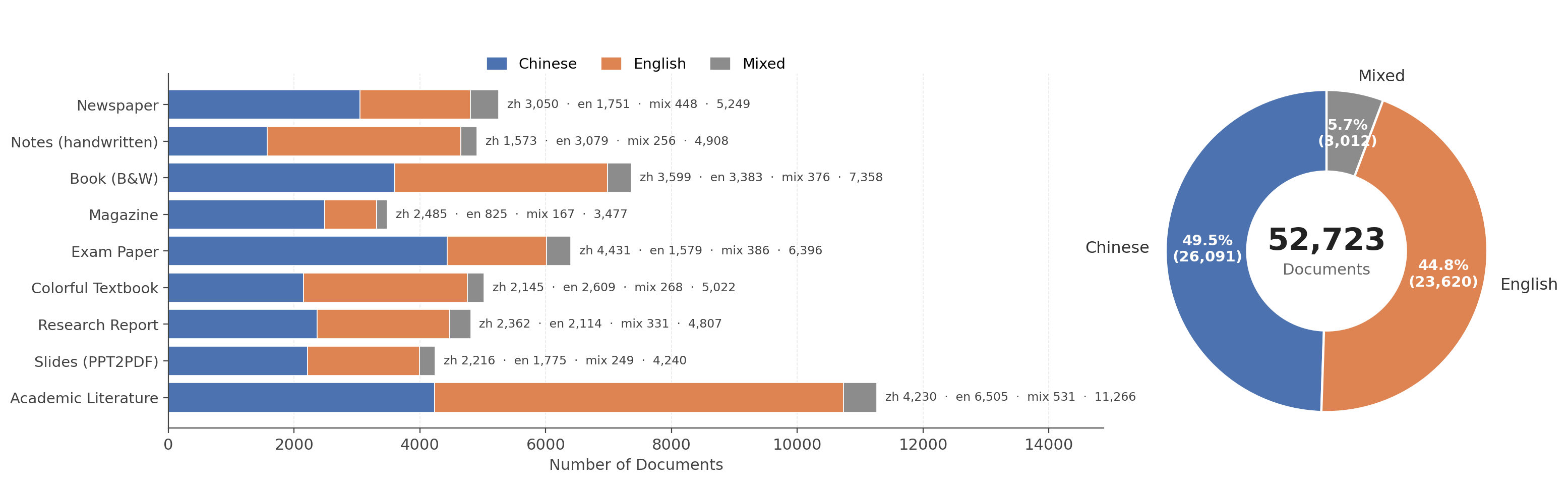}
  \caption{Language distribution of the Stage-I/II corpus (Scenario~A, domestic-oriented). Left: per-document-type Chinese/English/Mixed stacked bars; the per-row end label reports the absolute counts and the per-type total. Right: global mix over the 52{,}723 documents. Chinese-heavy types (Exam Paper, Magazine, Newspaper) skew Chinese, while types dominated by international archives (Notes, Academic Literature, Colorful Textbook) skew English.}
  \label{fig:lang-dist}
\end{figure*}

We adopt Scenario~A (Domestic-oriented) of the language-distribution plan. Chinese accounts for 49.5\% of the corpus, English for 44.8\%, and Chinese-English mixed documents for 5.7\%. The per-document-type split is reported in Table~\ref{tab:lang-dist}; Chinese-heavy types (Exam Paper, Magazine, Newspaper) skew Chinese, while types dominated by international archives (Notes, Academic Literature, Colorful Textbook) skew English. The full per-type language breakdown is visualised in Figure~\ref{fig:lang-dist}.

\begin{table}[h]
  \centering
  \caption{Realised per-document-type language distribution over the Stage-I/II corpus (Scenario~A, domestic-oriented). Counts are drawn from the seed-realised plan (random seed 20260717, $\sigma \approx 18\%$ on per-type counts and $\sigma \approx 2.5\%$ on per-language shares).}
  \label{tab:lang-dist}
  \resizebox{\linewidth}{!}{%
  \begin{tabular}{lrrr r}
    \toprule
    \textbf{Document Type} & \textbf{Chinese} & \textbf{English} & \textbf{Mixed} & \textbf{Total} \\
    \midrule
    Academic Literature &  4{,}230 &  6{,}505 &  531 & 11{,}266 \\
    Slides (PPT2PDF)    &  2{,}216 &  1{,}775 &  249 &  4{,}240 \\
    Research Report     &  2{,}362 &  2{,}114 &  331 &  4{,}807 \\
    Colorful Textbook   &  2{,}145 &  2{,}609 &  268 &  5{,}022 \\
    Exam Paper          &  4{,}431 &  1{,}579 &  386 &  6{,}396 \\
    Magazine            &  2{,}485 &    825   &  167 &  3{,}477 \\
    Book (B\&W)         &  3{,}599 &  3{,}383 &  376 &  7{,}358 \\
    Notes (handwritten) &  1{,}573 &  3{,}079 &  256 &  4{,}908 \\
    Newspaper           &  3{,}050 &  1{,}751 &  448 &  5{,}249 \\
    \midrule
    \textbf{Total}      & \textbf{26{,}091} & \textbf{23{,}620} & \textbf{3{,}012} & \textbf{52{,}723} \\
    \textbf{Proportion} & \textbf{49.5\%} & \textbf{44.8\%} & \textbf{5.7\%} & \textbf{100\%} \\
    \bottomrule
  \end{tabular}}
\end{table}

\subsubsection{Sampling Recipe}\label{app:sampling-recipe}

Per-type counts follow a Gaussian perturbation of a 50K plan with $\sigma \approx 18\%$ of the planned count, floored at 30\% of the target. Per-type zh / en / mixed shares are then perturbed by $\sigma \approx 2.5\%$ (and $\sigma \approx 1.5\%$ for the mixed slot), renormalised, and drawn from a multinomial conditioned on the realised per-type total. The full procedure is deterministic given the seed 20260717 and the realised numbers above.

\subsection{Stage-II RD-OPSD Corpus}\label{app:stage2-corpus}

Stage~II collects 52{,}723 PDFs covering the same nine document genres as Stage~I. Question--answer pairs are synthesised at scale with Qwen3-VL-235B acting as both the annotator and the judge. We design the annotation plan around four orthogonal dimensions and a 16-cell joint distribution, then filter the resulting corpus with the 120/40-DPI perplexity gap, perform a 2{,}000-instance SFT warm-up, and finally apply RD-OPSD with 15\% OCR mixed into the on-policy data.

\subsubsection{Four-Dimensional Question Annotation Plan}\label{app:qdims}

Each synthetic question is tagged along four binary dimensions:

\begin{itemize}
  \item \textbf{Task type.} Recognition questions require a span-level lookup or a numeric value visible on the page; reasoning questions chain at least two facts on the page. The marginal is 62\% recognition vs.\ 38\% reasoning because real QA logs are dominated by fact lookup.
  \item \textbf{Cross-modal grounding.} Cross-modal questions reference both a text span and a figure, table, or formula region; single-modal questions are text-only. The marginal is 30\% cross-modal vs.\ 70\% single-modal because text-only document types (Magazine, Book, Notes) are over-represented in the corpus.
  \item \textbf{Cross-document.} Cross-document questions require at least two distinct page IDs to be answered; single-document questions are answerable from one page. The marginal is 12\% cross-document vs.\ 88\% single-document because multi-document QA is the hardest and most expensive to label.
  \item \textbf{Response form.} Multiple-choice questions (MCQ) emit four options (A--D) with shuffled order; open-ended questions emit a 1--3-sentence factual answer. The marginal is 42\% MCQ vs.\ 58\% open-ended.
\end{itemize}

\subsubsection{16-Cell Joint Distribution}\label{app:joint-dist}

The four binary dimensions induce a $2\times2\times2\times2=16$ combinatorial grid. The joint probability of each cell is the product of the four marginals and is renormalised so that all 16 cells sum to one. Scaling the resulting distribution to the 52{,}723-document Stage-II corpus yields 163{,}626 synthetic questions, i.e.\ an average of 3.10 questions per document. Table~\ref{tab:joint-dist} reports the count of every cell.

\begin{table}[h]
  \centering
  \caption{Joint distribution of the 163{,}626 synthesised questions over the 16 cells defined by task types (Recognition/Reasoning) $\times$ input modality (Cross-modal/Single-modal) $\times$ evidence scope (Cross-doc/Single-doc) $\times$ question types (MCQ/Open-ended).}
  \label{tab:joint-dist}
  \resizebox{\linewidth}{!}{%
  \begin{tabular}{rlrr}
    \toprule
    \textbf{\#} & \textbf{Combo} & \textbf{Q count} & \textbf{Share} \\
    \midrule
    1  & Recog + SM + SD + Open     & 32{,}448 & 19.83\% \\
    2  & Recog + SM + SD + MCQ      & 23{,}494 & 14.36\% \\
    3  & Recog + CM + SD + Open     & 13{,}914 &  8.50\% \\
    4  & Recog + CM + SD + MCQ      & 10{,}072 &  6.16\% \\
    5  & Reas  + SM + SD + Open     & 19{,}890 & 12.16\% \\
    6  & Reas  + SM + SD + MCQ      & 14{,}398 &  8.80\% \\
    7  & Reas  + CM + SD + Open     &  8{,}540 &  5.22\% \\
    8  & Reas  + CM + SD + MCQ      &  6{,}182 &  3.78\% \\
    9  & Recog + SM + CD + Open     &  4{,}415 &  2.70\% \\
    10 & Recog + SM + CD + MCQ      &  3{,}196 &  1.95\% \\
    11 & Reas  + SM + CD + Open     &  2{,}709 &  1.66\% \\
    12 & Reas  + SM + CD + MCQ      &  1{,}961 &  1.20\% \\
    13 & Recog + CM + CD + Open     &  1{,}896 &  1.16\% \\
    14 & Recog + CM + CD + MCQ      &  1{,}372 &  0.84\% \\
    15 & Reas  + CM + CD + Open     &  1{,}164 &  0.71\% \\
    16 & Reas  + CM + CD + MCQ      &    833   &  0.51\% \\
    \midrule
    \multicolumn{2}{r}{\textbf{Total}} & \textbf{163{,}626} & \textbf{100.00\%} \\
    \bottomrule
  \end{tabular}}
\end{table}

\subsubsection{Per-Document-Type Quota}\label{app:per-doctype}

Different document types invite different question densities per page. Table~\ref{tab:per-doctype} reports the realised per-doc-type quotas used to instantiate the 163{,}626 synthesised questions. Exam papers contribute the largest share because their existing items can be re-used almost for free, while long-form books contribute the smallest share because only salient passages admit short, well-posed questions.

\begin{table}[h]
  \centering
  \caption{Per-document-type question quota over the Stage-II corpus.}
  \label{tab:per-doctype}
  \resizebox{\linewidth}{!}{%
  \begin{tabular}{lrrr}
    \toprule
    \textbf{Document Type} & \textbf{Docs} & \textbf{Q / doc} & \textbf{Total Q} \\
    \midrule
    Academic Literature & 11{,}266 & 3.5 & 39{,}431 \\
    Exam Paper          &  6{,}396 & 6.0 & 38{,}376 \\
    Colorful Textbook   &  5{,}022 & 4.5 & 22{,}599 \\
    Research Report     &  4{,}807 & 4.0 & 19{,}228 \\
    Newspaper           &  5{,}249 & 2.5 & 13{,}122 \\
    Notes (handwritten) &  4{,}908 & 2.0 &  9{,}816 \\
    Slides (PPT2PDF)    &  4{,}240 & 2.0 &  8{,}480 \\
    Book (B\&W)         &  7{,}358 & 1.0 &  7{,}358 \\
    Magazine            &  3{,}477 & 1.5 &  5{,}216 \\
    \midrule
    \textbf{Total}      & \textbf{52{,}723} & \textbf{3.10 (avg)} & \textbf{163{,}626} \\
    \bottomrule
  \end{tabular}}
\end{table}

\subsubsection{Sampling Strategy}\label{app:sampling}

Three additional rules govern the realisation of the joint distribution:

\begin{enumerate}
  \item \textbf{Per-doc quota cap.} For each document we draw 1--7 samples from the 16-cell distribution, weighted by $\mathrm{target\_count}[\mathrm{combo}]/\mathrm{total\_q}$. This guarantees exact global proportions while still allowing doc-internal variety to depend on content type.
  \item \textbf{Doc-type-aware re-weighting.} Exam-paper documents emit MCQ at ratio 0.9 because they are already MCQ-rich, while long-form books emit MCQ at ratio 0.2. The marginal numbers reported above are corpus-level averages, not doc-level.
  \item \textbf{Cross-doc and cross-modal mining.} For the 12\% cross-document cells we sample 2--5 documents of the same type, cluster them by topic embedding, and prompt the LLM to ask a question that requires both documents. For the 30\% cross-modal cells we restrict the pool to documents that actually contain figures, tables, or charts (using layout annotations of the OmniDocBench style).
\end{enumerate}

\subsubsection{LLM Annotation Prompt}\label{app:prompt}

The annotator prompt used by Qwen3-VL-235B is the system-level skeleton in Figure~\ref{fig:combined-prompt-autonomous}. A second pass by a judge LLM verifies each item against the page and discards items whose self-check fails before they enter the dataset.

\begin{figure*}[htbp]
  \centering
  \begin{tcolorbox}[
    colback=gray!3,
    colframe=gray!60,
    arc=2pt,
    boxrule=0.6pt,
    fontupper=\small,
    title=\textbf{System and User Prompt: Autonomous 4D Synthetic Data Generation Engine}, 
    coltitle=black,               
    colbacktitle=gray!18,         
    fonttitle=\bfseries\small,    
    left=8pt, right=8pt, top=6pt, bottom=6pt
  ]
  \raggedright

  \textcolor{blue!80!black}{\textbf{[SYSTEM PROMPT]}}\\[3pt]
  You are an advanced synthetic data engine for Visual Document Understanding (VDU) tasks. Your goal is to analyze input document pages, identify fine-grained visual features, automatically classify the task into a 4D taxonomy, and synthesize high-quality QA pairs.\\[4pt]
  \textbf{Resolution-Sensitivity Directive (CRITICAL):} You MUST ground your question on fine-grained visual details that require high resolution to read clearly (e.g., small footnote fonts, sub-table indices, chart axis ticks, mathematical subscripts, or dense legend keys).\\[4pt]
  \textbf{Autonomous 4D Classification Guidelines:}\\
  Analyze the document and dynamically assign the question to one category along each of the 4 axes:
  \begin{itemize}[leftmargin=12pt, topsep=1pt, itemsep=0pt, parsep=1pt]
    \item \textbf{Task Type}: \textit{Recognition} (direct OCR lookup/value extraction) vs. \textit{Reasoning} (multi-step logic or arithmetic $\ge 2$ steps).
    \item \textbf{Input Modality}: \textit{Single-modal} (text-only OR layout-only) vs. \textit{Cross-modal} (bridges text with charts, tables, or diagrams).
    \item \textbf{Evidence Scope}: \textit{Single-doc} (contained in primary page) vs. \textit{Cross-doc} (requires context pages).
    \item \textbf{Question Form}: \textit{MCQ} (generate 4 options with high-quality traps) vs. \textit{Open-ended} (concise factual answer).
  \end{itemize}

  \vspace{4pt}
  \hrule height 0.4pt
  \vspace{6pt}

  \textcolor{blue!80!black}{\textbf{[USER PROMPT]}}\\[3pt]
  \textbf{Input Specifications:}\\
  - \texttt{Primary Document Page}: [Attached Image 1]\\
  - \texttt{Context Pages} (if available): [Attached Images 2..N]\\[4pt]

  \textbf{Execution Workflow:}\\
  1. Scan the document image(s) and locate high-resolution dependent elements.\\
  2. Autonomously select the most natural 4D target combination that fits the discovered visual region.\\
  3. Formulate a challenging question and gold answer based on the selected combination.\\
  4. If \textit{MCQ} is selected, generate \textbf{at least 4} plausible distractors (e.g., optical similarity errors like '8' vs 'B', misaligned row reads, or calculation mistakes).\\[4pt]

  \textbf{Output JSON Schema (Strict):}\\
  \texttt{\{\\
  \hspace*{1.2em}"thought\_process": "<CoT: locate visual anchor -> determine 4D combination -> synthesize QA>",\\
  \hspace*{1.2em}"visual\_anchor": "<description of the target high-res visual element>",\\
  \hspace*{1.2em}"target\_combination": "<e.g., Recognition + Cross-modal + Single-doc + MCQ>",\\
  \hspace*{1.2em}"question": "<question string in document's native language>",\\
  \hspace*{1.2em}"options": ["A. ...", "B. ...", "C. ...", "D. ..."], \quad // null if Open-ended\\
  \hspace*{1.2em}"answer": "<gold answer string or option letter>",\\
  \hspace*{1.2em}"evidence\_pages": [...] // Page indices used as evidence \\
  \}}
  \end{tcolorbox}
  \caption{Unified System and User Prompt for autonomous dataset synthesis. Instead of hardcoded tags, Qwen3-235B-A22B dynamically detects fine-grained visual anchors, determines the appropriate 4D taxonomy label, and generates corresponding QA pairs.}
  \label{fig:combined-prompt-autonomous}
\end{figure*}

\subsubsection{Synthetic-Data Distribution}\label{app:dist-figures}

\begin{figure*}[h]
  \centering
  \includegraphics[width=0.8\linewidth]{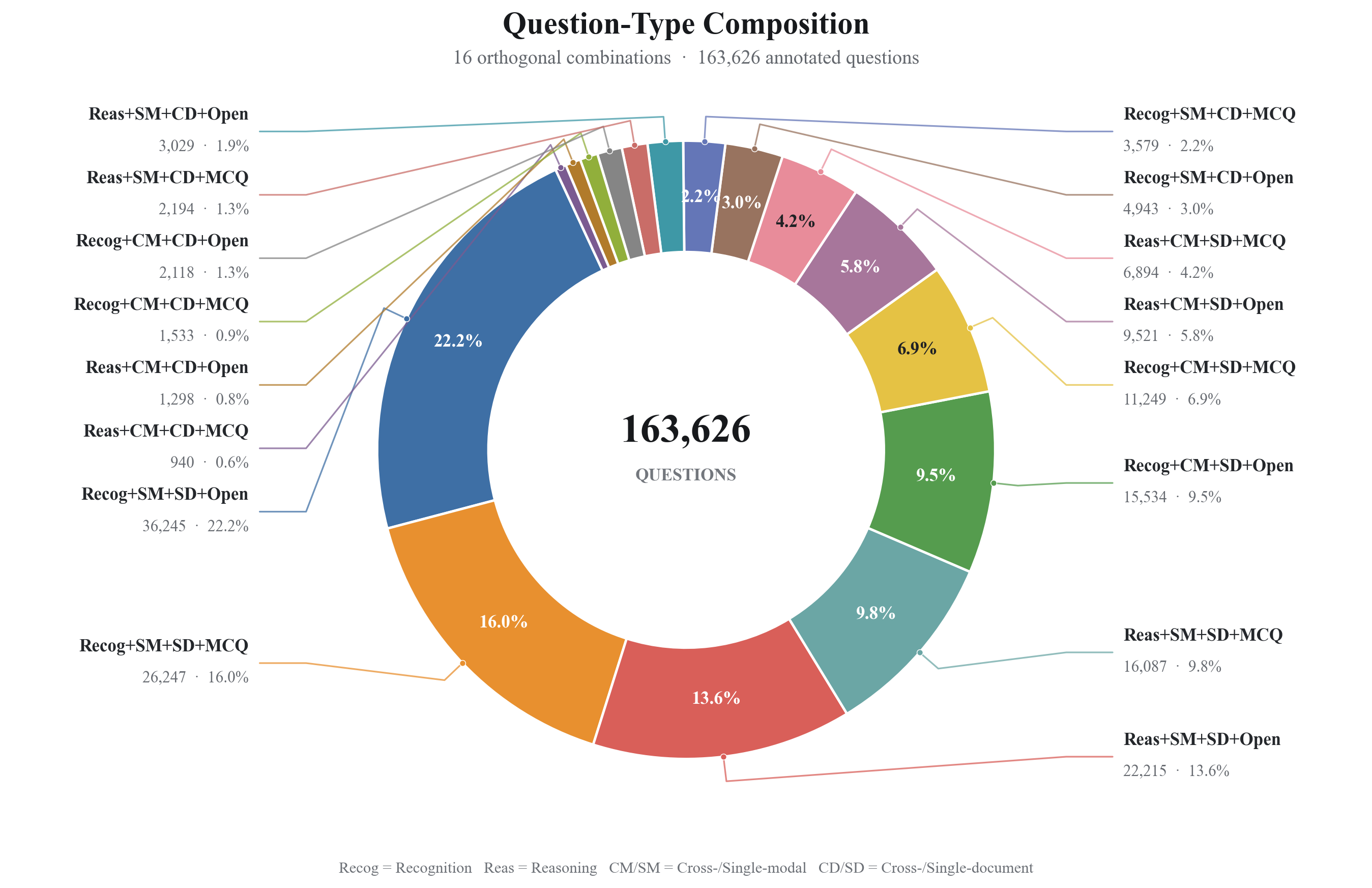}
  \caption{Joint distribution of the 163{,}626 synthesised questions across the 16 cells.}
  \label{fig:qa-pie}
\end{figure*}

\begin{figure*}[h]
  \centering
  \includegraphics[width=0.8\linewidth]{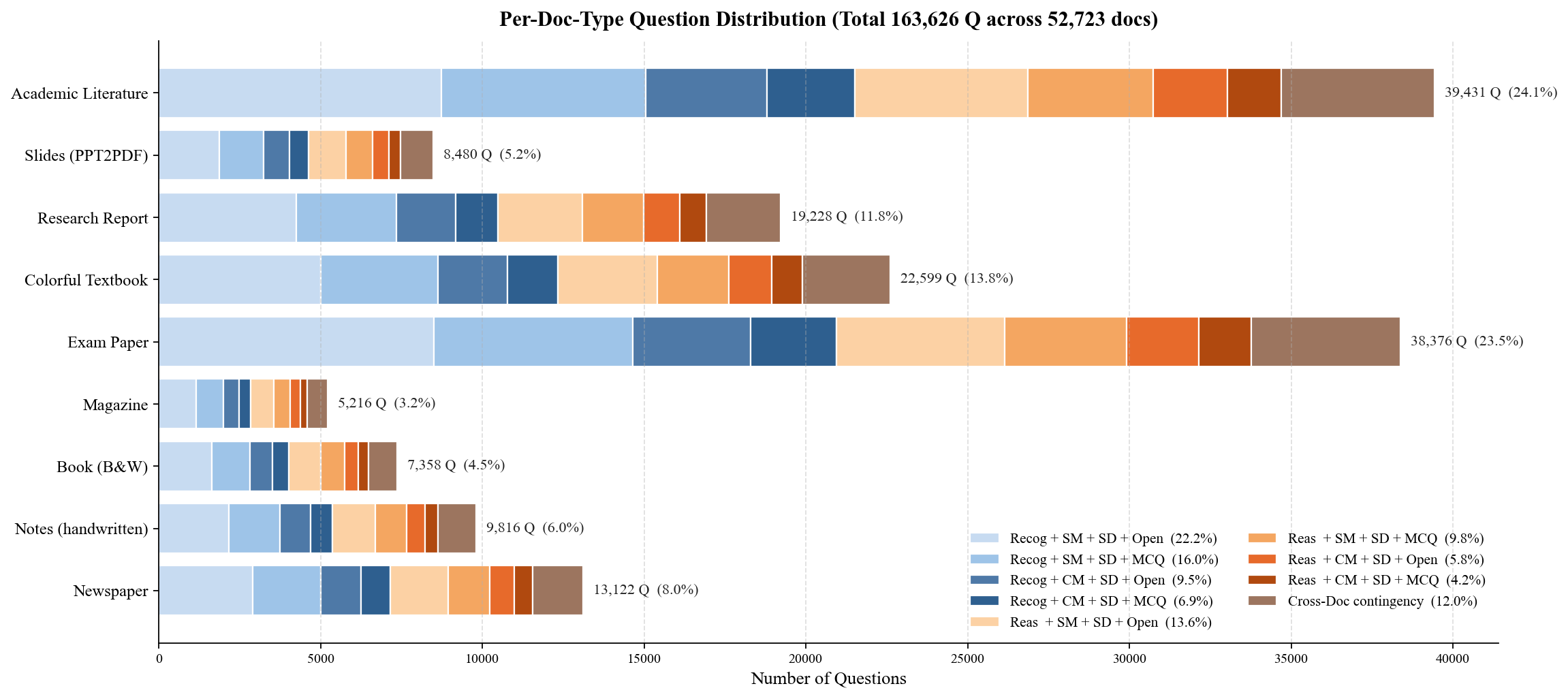}
  \caption{Per-document-type distribution of the synthesised questions.}
  \label{fig:qa-doctype}
\end{figure*}

\begin{figure*}[h]
  \centering
  \includegraphics[width=0.8\linewidth]{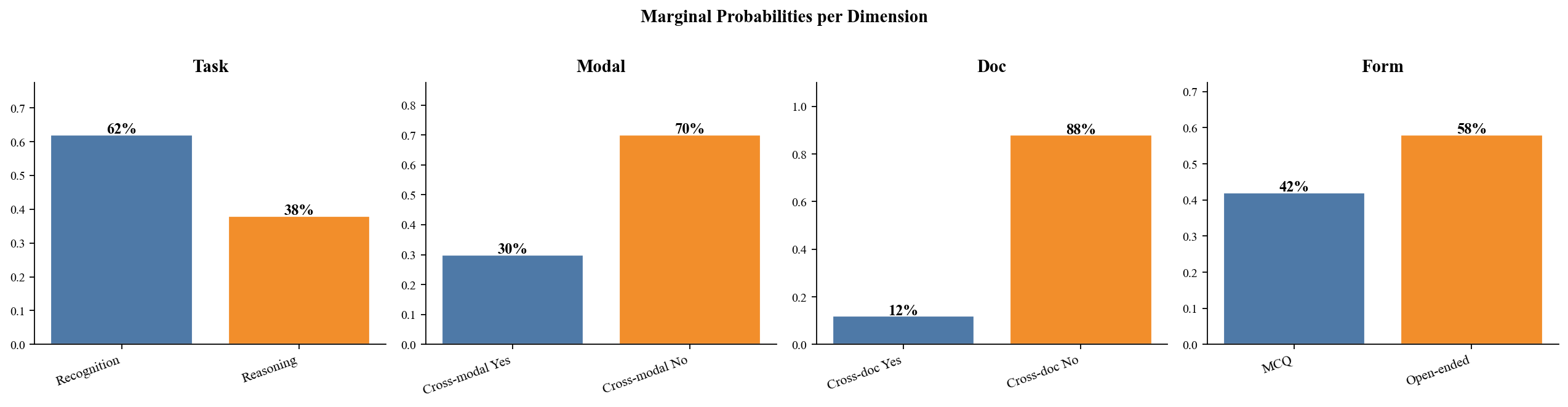}
  \caption{Marginal distributions of the four input levers: Task type, Cross-modal, Cross-document, Response form.}
  \label{fig:qa-marginals}
\end{figure*}

Figures~\ref{fig:qa-pie}--\ref{fig:qa-marginals} visualise the realised distribution. Figure~\ref{fig:qa-pie} shows the 16-cell donut chart, Figure~\ref{fig:qa-doctype} reports the per-document-type stacked breakdown, and Figure~\ref{fig:qa-marginals} plots the four marginals (Task, Modal, Doc, Form) that act as the input levers of the sampling procedure.

\subsection{Stage-III RLVR Corpus}

We do not run RLVR on the full training splits of the ten VDU benchmarks. Instead, three layers of filtering funnel the candidate pool down to a verifiable, de-duplicated, resolution-sensitive mixture that fits on-policy rollouts on eight A800 GPUs.

\subsubsection{Three-Layer Filtering Funnel}\label{app:rlvr-funnel}

\paragraph{Layer 1 --- Verifiable-only.}
Open-generation questions (VisualMRC free-form answers, TextCaps descriptions) cannot be rewarded by a rule, so they are removed outright. We retain every DocVQA, InfoVQA, ChartQA, WTQ, TabFact, DeepForm, and KLC instance, the verifiable subset of TextVQA (multiple-choice and short-extractive), and the OCR-stream that is kept around to prevent recognition degradation.

\paragraph{Layer 2 --- De-duplication and per-benchmark quotas.}
The candidate pool comes from ten independent benchmarks, so cross-benchmark overlaps (the same Wikipedia page reused by DocVQA, InfoVQA, VisualMRC, and TextVQA; the same chart reused by ChartQA and InfoVQA) and Stage~II self-overlaps (synthetic questions covering the same PDF page as the benchmark train split) are common. We globally de-duplicate by document-page image fingerprint (perceptual hash of the rendered page), drop every duplicate page's questions, keep at most one representative question per page, and remove any page whose fingerprint also appears in a Table~1 or Table~2 test split. After de-duplication we cap the large splits (DocVQA, TextVQA, TabFact) so that the table-and-chart signal is not drowned out.

\paragraph{Layer 3 --- Resolution-differential perplexity filter.}
For each remaining question $q$ the teacher at 120~DPI produces a gold answer $y^\star$. We compute
\begin{equation}
  \Delta\mathrm{ppl}(q)=\mathrm{ppl}(y^\star\mid I^{l}{=}40\mathrm{DPI},q)
  -\mathrm{ppl}(y^\star\mid I^{h}{=}120\mathrm{DPI},q)
\end{equation}
and keep only those with $\Delta\mathrm{ppl}(q)>\tau$, i.e.\ the questions whose answer is easy at 120~DPI but hard at 40~DPI. These are exactly the questions where DRFF matters and where RLVR should invest rollout budget.

The mixture also keeps a \textbf{fixed 15\% OCR slice} (sourced from MinerU-style supervised OCR; rollout outputs are closed during scoring) so that pure reinforcement does not collapse recognition accuracy. Finally, Stage~II synthetic data is \emph{replayed} at 15\% of the filtered benchmark pool, following the standard LLM post-training convention that pre-existing high-quality data should be revisited but not dominate the new signal.

\subsubsection{Retain Statistics}

The expected retain rates of the funnel are summarised in Table~\ref{tab:rlvr-funnel}. Numbers are \emph{predictive} (estimated from the published train splits and VDU-de-duplication experience) and are intended to scope compute and disk; the final mixture in the released run is reported in the main paper.

\begin{table}[h]
  \centering
  \caption{Three-layer RLVR funnel and predicted retain rates. ``Original'' is the sum of the official train splits of the ten VDU benchmarks.}
  \label{tab:rlvr-funnel}
  \resizebox{\linewidth}{!}{%
  \begin{tabular}{lrrr}
    \toprule
    \textbf{Stage} & \textbf{Retain} & \textbf{Relative} & \textbf{Cumulative} \\
    \midrule
    Original (10 train splits) & 265{,}415 & 100.0\% & 100.0\% \\
    Layer 1 (verifiable only) & 209{,}521 & 78.9\% & 78.9\% \\
    Layer 2 (de-dup + quota)   & 121{,}859 & 45.9\% & 45.9\% \\
    Layer 3 ($\Delta$ppl filter) &  55{,}508 & 20.9\% & 20.9\% \\
    \quad + 15\% OCR fixed slice (separate) & 8{,}221 & 3.1\% & 24.0\% \\
    \quad + 15\% Stage~II replay (separate)  & 24{,}335 & 9.2\% & 33.2\% \\
    \textbf{Final RLVR mixture} & \textbf{88{,}064} & --- & \textbf{33.2\%} \\
    \bottomrule
  \end{tabular}}
\end{table}

The resulting mixture contains $\sim$88k verifiable instances, dominated by the L1-verifiable subset (78.9\% of original) and trimmed to $\sim$55k by the resolution-differential filter, with the 15\% OCR guard and the 15\% Stage~II replay added on top. Verifiable types cover multiple-choice, extractive, arithmetic, table, and chart questions, all scored by the rule-based verifier introduced in the main paper. The compact context produced by \method{} is what makes on-policy rollout at this scale affordable on 8\,$\times$\,A800.

\section{C Implementation Details}\label{app:implementation}

\subsection{Hyperparameters Setting}

We build \method{} on Qwen3-VL-8B. Each page is rendered at 120~DPI for the native-resolution stream and at 40~DPI for the thumbnail stream. We use $N_q=128$ learnable queries per page. Resolution-conditioned LoRA is applied only to the thumbnail stream, with rank $r=16$ and scaling factor $\alpha=32$; the native-resolution path retains its pretrained Qwen3-VL weights.
DRFF operates on visual features of width $d_v=1{,}152$. Its learnable-query attention (LQA) uses $H_{\mathrm{attn}}=16$ heads, giving a per-head dimension of $d_v/H_{\mathrm{attn}}=72$, and its feed-forward layers have width $4d_v=4{,}608$. The thumbnail-conditioned gate is a linear map $W_g\in\mathbb{R}^{d_v\times d_v}$ followed by a sigmoid. A two-layer MLP with GELU activation and LayerNorm then projects the differential features into the LLM interface dimension $d_m$, matching the output dimension of the thumbnail merger. Across all augmented visual modules, the trainable overhead is $211\,\mathrm{M}$ parameters, or approximately $2.63\%$ of the 8B backbone. Table~\ref{tab:hyperparams} summarises the principal architectural hyperparameters.

\begin{table}[h]
  \centering
  \caption{Principal hyperparameters of the augmented visual component.}
  \label{tab:hyperparams}
  \resizebox{\linewidth}{!}{%
  \begin{tabular}{l l l}
    \toprule
    \textbf{Hyperparameter} & \textbf{Value} & \textbf{Description} \\
    \midrule
    $N_q$                     & 128      & Learnable detail queries per page \\
    $r$                       & 16       & LoRA rank for the thumbnail stream \\
    $\alpha$                  & 32       & LoRA scaling factor \\
    $d_v$                     & 1{,}152  & LQA input width \\
    $H_{\mathrm{attn}}$       & 16       & Number of LQA heads \\
    $d_v/H_{\mathrm{attn}}$  & 72       & Query/key/value width per head \\
    $d_{\mathrm{ffn}}=4d_v$  & 4{,}608  & LQA feed-forward width \\
    \bottomrule
  \end{tabular}}
\end{table}

\subsection{Training Configuration}

We implement the training pipeline with Hugging Face Transformers and PyTorch and run all three stages on eight NVIDIA A800 GPUs. Stage~I optimises only the augmented visual modules for 1{,}000 steps. Stage~II freezes the complete visual component and optimises the LLM for 1{,}200 steps, beginning with the 2{,}000-instance SFT warm-up described in the main paper and then applying RD-OPSD. Stage~III retains the frozen visual component and updates the LLM for 200 steps with a group-relative policy objective. Tables~\ref{tab:stage-summary} and~\ref{tab:stage-hparams} summarise the data and optimisation settings, respectively.

\begin{table*}[t]
  \centering
  \small
  \setlength{\tabcolsep}{4pt}
  \caption{Data and objectives used in the three training stages. The Stage~III count is the planned mixture obtained from the filtering estimates in Table~\ref{tab:rlvr-funnel}.}
  \label{tab:stage-summary}
  \begin{tabular}{lllll}
    \toprule
    \textbf{Stage} & \textbf{Objective} & \textbf{Method} & \textbf{Data Source} & \textbf{Data Volume} \\
    \midrule
    Stage~I: OCR alignment & Visual--language alignment & Supervised OCR & Collected documents & 52{,}723 documents \\
    Stage~II: RD-OPSD & Compact-context alignment & SFT warm-up and RD-OPSD & Synthesised QA candidates & 163{,}626 candidates \\
    Stage~III: RLVR & Verifiable VDU reasoning & Group-relative RLVR & Filtered VDU data + replay & $\sim$88{,}000 instances \\
    \bottomrule
  \end{tabular}
\end{table*}

The \textbf{Added Modules} column in Table~\ref{tab:stage-hparams} covers the resolution-conditioned LoRA, thumbnail mergers, query extractors, gates, and output projections. \textbf{Visual Backbone} denotes the pretrained Qwen3-VL vision encoder and original merger, and \textbf{LLM} denotes the language model. The check marks indicate the parameter groups updated at each stage.

\begin{table}[t]
  \centering
  \caption{Optimisation settings and trainable parameter groups for each stage.}
  \label{tab:stage-hparams}
  \resizebox{\linewidth}{!}{%
  \begin{tabular}{lcccccc}
    \toprule
    \multirow{2}{*}{\textbf{Stage}} & \multirow{2}{*}{\textbf{Learning Rate}} & \multirow{2}{*}{\textbf{Batch Size}} & \multirow{2}{*}{\textbf{Steps}} & \multicolumn{3}{c}{\textbf{Trainable Parameters}} \\
    \cmidrule(lr){5-7}
    & & & & \multirow{2}{*}{\textbf{Added Modules}} & \multirow{2}{*}{\textbf{Visual Backbone}} & \multirow{2}{*}{\textbf{LLM}} \\
    & & & & & & \\
    \midrule
    Stage~I: OCR alignment & $1 \times 10^{-4}$ & 16 & 1{,}000 & $\checkmark$ & $\times$ & $\times$ \\
    Stage~II: RD-OPSD      & $1 \times 10^{-5}$ &  8 & 1{,}200 & $\times$ & $\times$ & $\checkmark$ \\
    Stage~III: RLVR        & $5 \times 10^{-6}$ & 32 &   200 & $\times$ & $\times$ & $\checkmark$ \\
    \bottomrule
  \end{tabular}}
\end{table}

\section{D Additional Results}\label{app:additional-results}

\subsection{Efficiency Across Document Lengths}

We measure time to first token (TTFT) and peak prefill memory on PDFs containing $p\in\{10,20,50,100\}$ pages. Table~\ref{tab:efficiency} reports both metrics and the number of non-padding visual tokens contributed by each page. Ratios in parentheses are relative to Qwen3-VL at the same document length.

\begin{table*}[t]
  \centering
  \caption{Efficiency on PDFs of different lengths. The upper block reports TTFT in milliseconds; the lower block reports peak prefill memory in GiB. Lower values are better.}
  \label{tab:efficiency}
  \scriptsize
  \begin{tabular}{l l c c c c c}
    \toprule
    \textbf{Model} & \textbf{Encoding} & \textbf{Tokens/page} & $\boldsymbol{p=10}$ & $\boldsymbol{p=20}$ & $\boldsymbol{p=50}$ & $\boldsymbol{p=100}$ \\
    \midrule
    \rowcolor{gray!15} \multicolumn{7}{l}{\textbf{Time to first token (ms)}} \\
    Qwen3-VL~\cite{qwen2025qwen3vl}  & Native resolution & 1{,}312 & \textbf{85.2} & \textbf{73.0} & \textbf{57.0} & \textbf{80.4} \\
    \method{} (ours)                  & Resolution differential & 282 & 131.2 (1.5$\times$) & 142.2 (2.0$\times$) & 131.3 (2.3$\times$) & 161.2 (2.0$\times$) \\
    mPLUG-DocOwl1.5~\cite{hu2024mplugdocowl15} & Non-native resolution & 1{,}698 & 436.4 (5.1$\times$) & 835.2 (11.4$\times$) & 2{,}153.4 (37.8$\times$) & 4{,}064.0 (50.5$\times$) \\
    \midrule
    \rowcolor{gray!15} \multicolumn{7}{l}{\textbf{Peak prefill memory (GiB)}} \\
    Qwen3-VL~\cite{qwen2025qwen3vl} & Native resolution & 1{,}312 & 16.63 & 16.93 & 17.44 & 19.34 \\
    \method{} (ours)                  & Resolution differential & 282 & \textbf{9.57} (0.6$\times$) & \textbf{9.92} (0.6$\times$) & \textbf{10.51} (0.6$\times$) & \textbf{12.72} (0.7$\times$) \\
    mPLUG-DocOwl1.5~\cite{hu2024mplugdocowl15} & Non-native resolution & 1{,}698 & 15.80 (0.95$\times$) & 31.59 (1.9$\times$) & 58.44 (3.4$\times$) & 97.05 (5.0$\times$) \\
    \bottomrule
  \end{tabular}
\end{table*}

mPLUG-DocOwl1.5 contributes approximately 1{,}698 visual tokens per page. Its visual prefix therefore grows linearly with the page count, while self-attention over that prefix grows quadratically. At 100 pages, it requires 97.05~GiB of peak memory and 4{,}064.0~ms TTFT. This latency is approximately $25.2\times$ that of \method{} (161.2~ms) and $50.5\times$ that of Qwen3-VL (80.4~ms). Its memory requirement also exceeds the 80-GiB capacity of a single A800. Qwen3-VL has lower TTFT than \method{} because \method{} performs dual-stream visual encoding; this additional cost is incurred during prefill rather than autoregressive decoding.

For \method{}, each page contributes 282 non-padding visual tokens: 128 abstract detail tokens and 154 thumbnail tokens. This count is $4.65\times$ smaller than the 1{,}312-token Qwen3-VL baseline and $6.02\times$ smaller than the 1{,}698-token mPLUG-DocOwl1.5 baseline. As defined in the main paper, the reconstructed position grid can add $N_p<W_l$ null tokens per page; the exact LLM prefix length is therefore $(282+N_p)p$. Peak memory for \method{} grows from 9.57~GiB at 10 pages to 12.72~GiB at 100 pages, a factor of $1.33$. The corresponding factors are $1.16$ for Qwen3-VL and $6.14$ for mPLUG-DocOwl1.5.

\subsection{Controlling for Visual-Context Length in Stage-II SFT}

\begin{figure}[t]
  \centering
  \includegraphics[width=0.95\linewidth]{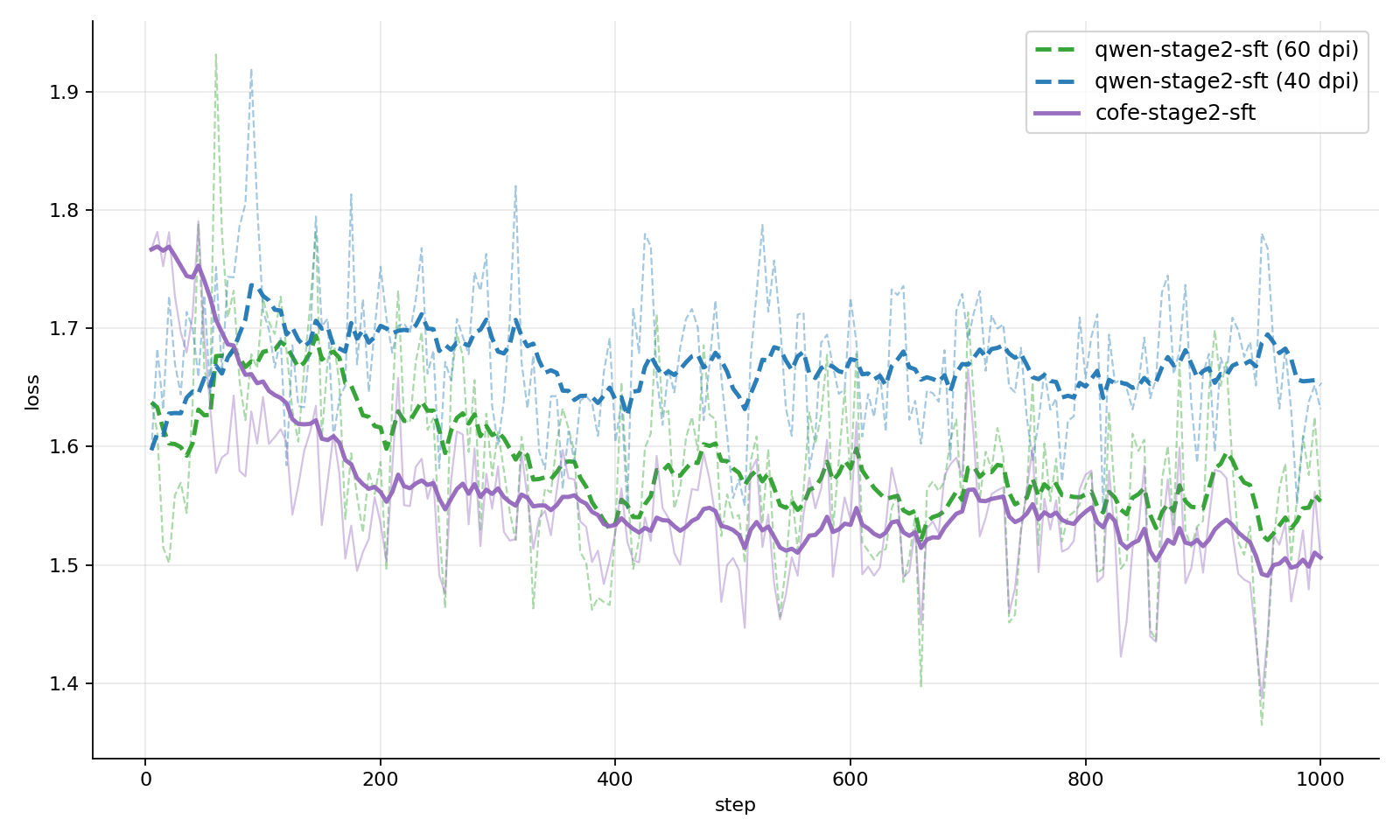}
  \caption{Stage-II SFT loss under controlled visual-context lengths. Dashed curves show Qwen3-VL at 40~DPI (154 visual tokens) and 60~DPI (336 visual tokens), while the solid curve shows \method{} (282 visual tokens). Thick lines denote smoothed losses, and lighter lines show the corresponding per-step values.}
  \label{fig:stage2-context-control}
\end{figure}

The two-stage comparison in the main paper uses 40-DPI inputs for Qwen3-VL, which contribute only 154 visual tokens per page, whereas \method{} contributes 282; its lower Stage-II loss could therefore reflect a larger visual context rather than the proposed architecture. To control for this factor, we repeat the same protocol---first aligning the visual component with the LLM frozen, then freezing the aligned visual component and fine-tuning only the LLM---and compare \method{} with Qwen3-VL rendered at both 40 and 60~DPI. The 60-DPI baseline contributes 336 visual tokens per page, slightly exceeding \method{}'s token budget. Figure~\ref{fig:stage2-context-control} shows that increasing Qwen3-VL from 40 to 60~DPI substantially reduces its SFT loss, but its smoothed curve still converges near 1.55, compared with approximately 1.50 for \method{} and 1.66 for the 40-DPI baseline. Because \method{} retains the lowest late-stage loss even against a baseline with more visual tokens, the gain cannot be explained solely by context length and instead supports the benefit of its coarse-plus-fine representation.

\subsection{RD-OPSD Optimisation Traces Across Model Scales}

\begin{figure*}[t]
  \centering
  \begin{subfigure}[t]{0.48\linewidth}\centering
    \includegraphics[width=\linewidth]{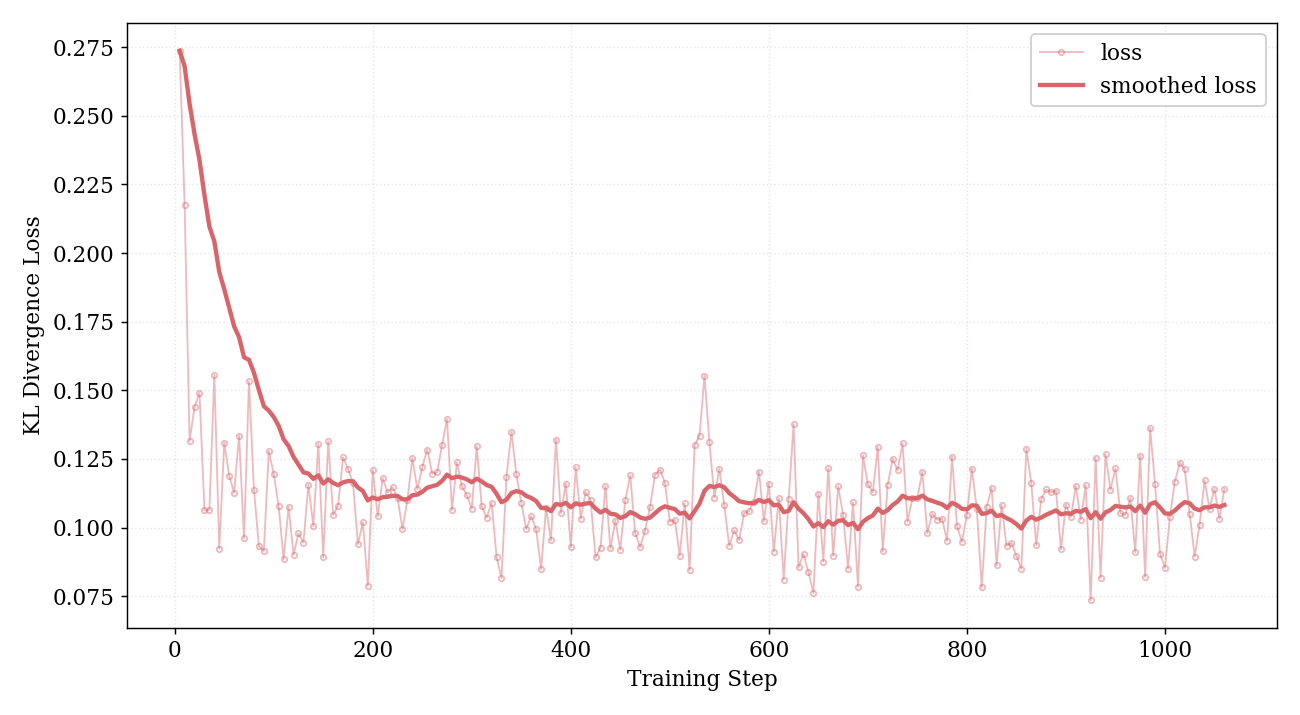}
    \caption{At 8B scale, the smoothed KL divergence decreases from approximately $0.275$ to $0.10$ within 200 steps and then stabilises.}
    \label{fig:kl-loss-8b}
  \end{subfigure}\hfill
  \begin{subfigure}[t]{0.48\linewidth}\centering
    \includegraphics[width=\linewidth]{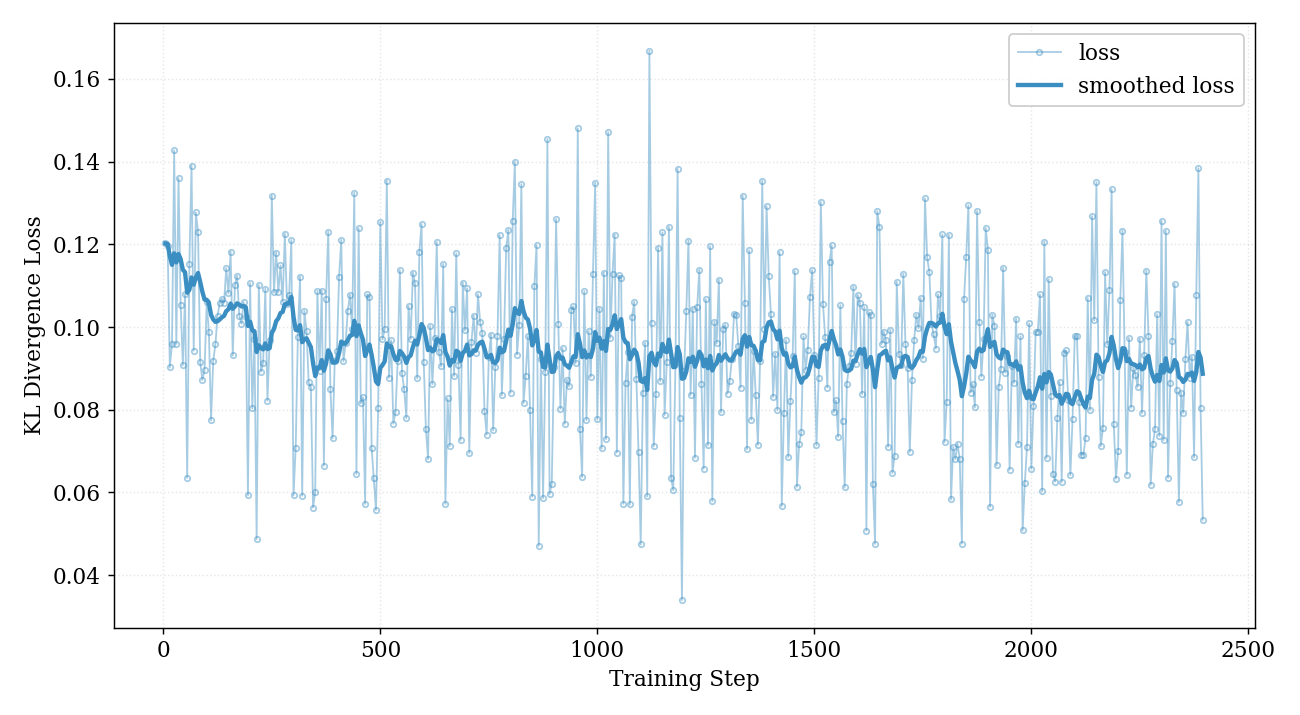}
    \caption{At 4B scale, the smoothed KL divergence decreases from approximately $0.12$ and then fluctuates around $0.09$--$0.10$.}
    \label{fig:kl-loss-4b}
  \end{subfigure}
  \caption{Student-side KL divergence changing with RD-OPSD training runs.}
  \label{fig:kl-loss-8b-4b}
\end{figure*}

Figure~\ref{fig:kl-loss-8b-4b} shows the KL divergence changing with RD-OPSD runs for Qwen3-VL-8B and Qwen3-VL-4B CoFE. Under the 8B setting, the smoothed KL divergence decreases from approximately $0.275$ to $0.10$ during the first 200 steps and then remains near that level. Under the 4B setting, it decreases from approximately $0.12$ to a noisier band around $0.09$--$0.10$. Neither trace exhibits late-stage divergence over its recorded interval. Because the runs have different lengths and the KL scale is model-dependent, these curves demonstrate optimisation stability but do not, by themselves, establish that one model scale yields better downstream accuracy. 
Due to the constrained time, we adopt the 8B backbone for the main experiments to ensure experimental efficiency and leave a controlled scale comparison to future work.

\subsection{Attention Analysis}

\begin{figure}[t]
  \centering
  \includegraphics[width=0.95\linewidth]{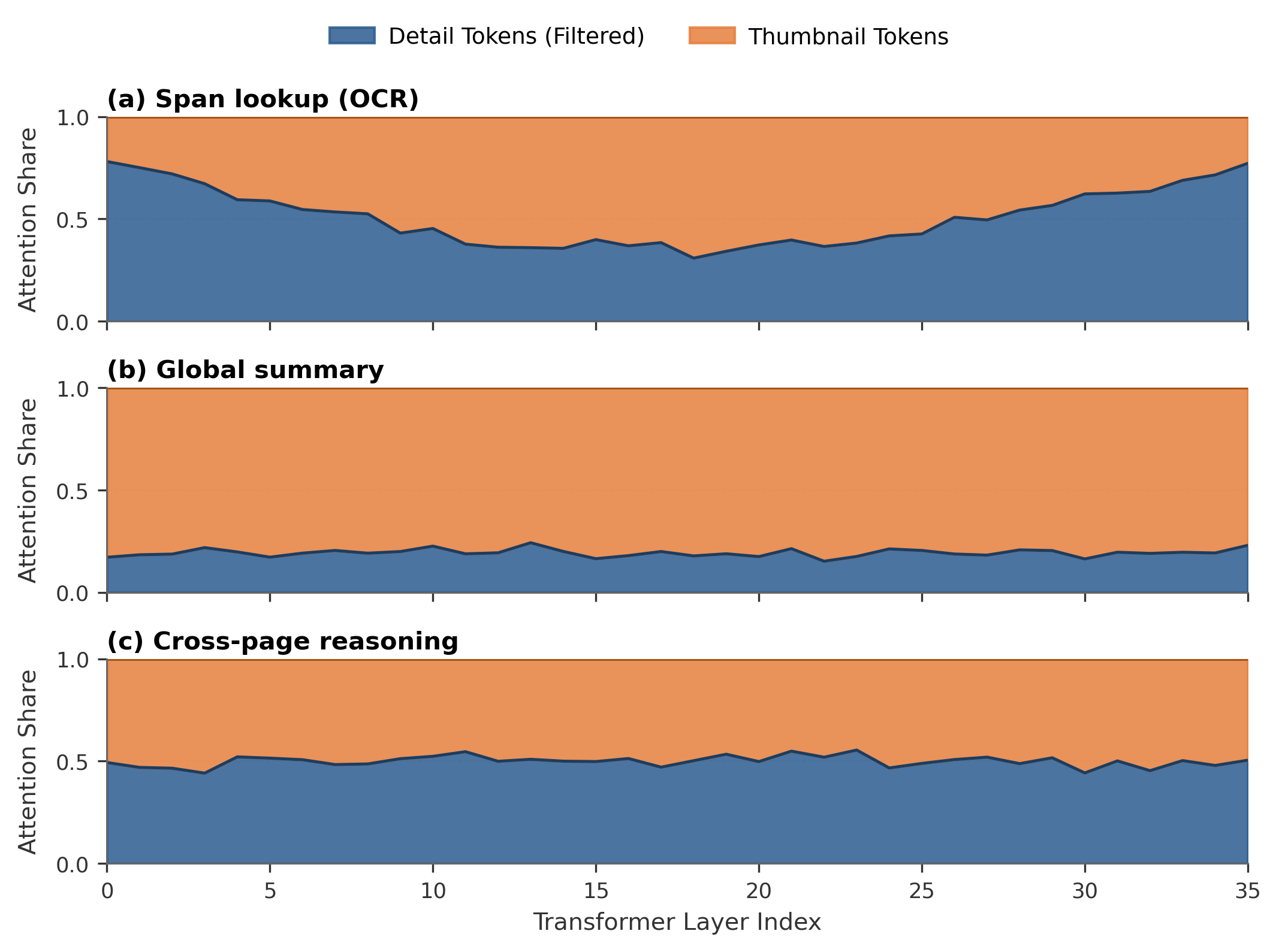}
  \caption{Layer-wise allocation of visual attention between detail tokens (blue) and thumbnail tokens (orange). Each panel averages 50 instances and all 32 attention heads. Span lookup exhibits a U-shaped detail profile, global summary remains thumbnail dominant, and cross-page reasoning distributes attention across both streams.}
  \label{fig:layer-split}
\end{figure}

We first examine how the LLM allocates attention between the two visual streams produced by DRFF: 128 abstract detail tokens extracted from the 120-DPI page and 154 thumbnail tokens obtained from the 40-DPI rendering. We sample 50 instances from each of three task families in the Stage~II corpus (Appendix~B): span lookup, which requires locating a text span or numerical value; global summary, which requires page-level aggregation; and cross-page reasoning, which requires evidence from multiple pages. For each instance, we perform a forward pass with \texttt{output\_attentions=True}, isolate the visual columns of the LLM attention maps, and compute the proportions assigned to the detail and thumbnail tokens, averaging over all instances and 32 attention heads at each of the 36 transformer layers. As shown in Figure~\ref{fig:layer-split}, span lookup produces a U-shaped detail-attention profile, decreasing from approximately 0.65 in the early layers to 0.40 in the middle layers before rising to 0.55 near the output; this pattern suggests early retrieval of fine-grained evidence, intermediate integration with global context, and renewed access to detail during answer generation. By contrast, the detail-token share for global summary remains close to 0.20, indicating that the thumbnail stream carries most of the page-level information, whereas cross-page reasoning maintains a more balanced share of approximately 0.45 with a modest middle-layer increase, consistent with thumbnail-based page navigation followed by detail-level grounding. These task-dependent patterns demonstrate that the two streams serve complementary roles rather than contributing uniformly across tasks and layers.

\begin{figure*}[p]
  \setlength{\fboxsep}{0pt}\setlength{\fboxrule}{0.4pt}
  \centering

  \fbox{\includegraphics[width=0.18\linewidth]{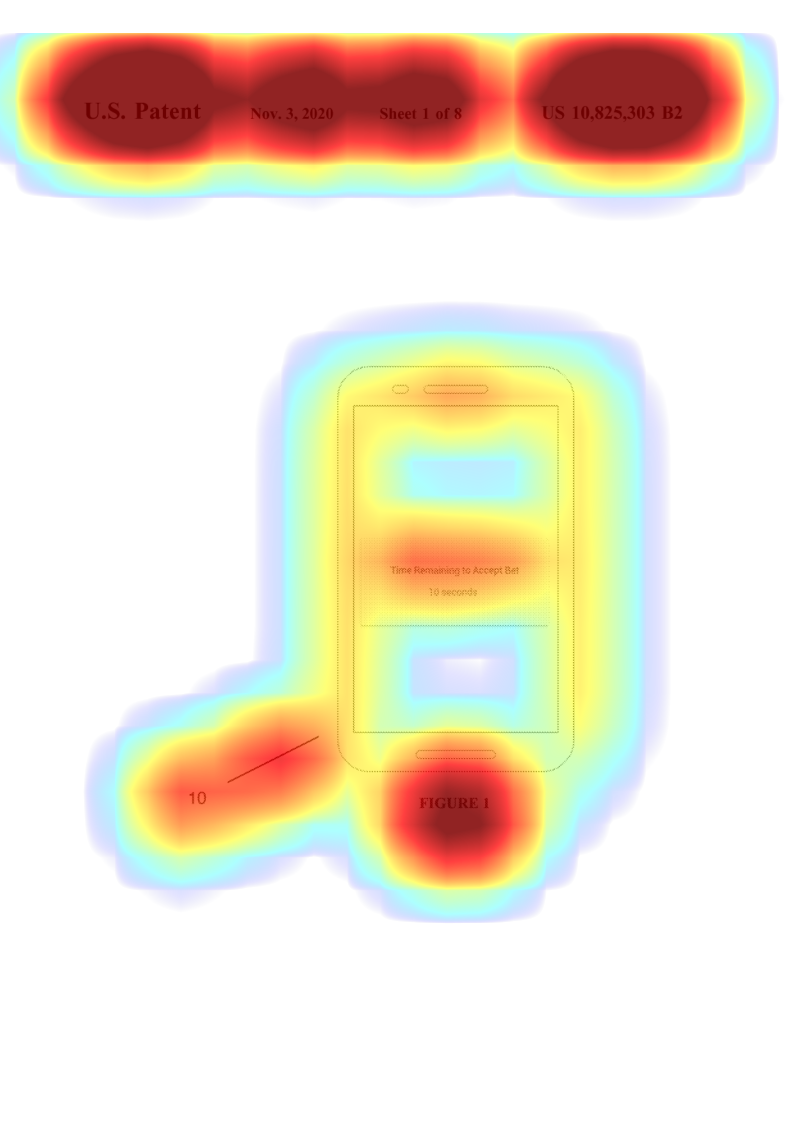}}\hfill
  \fbox{\includegraphics[width=0.18\linewidth]{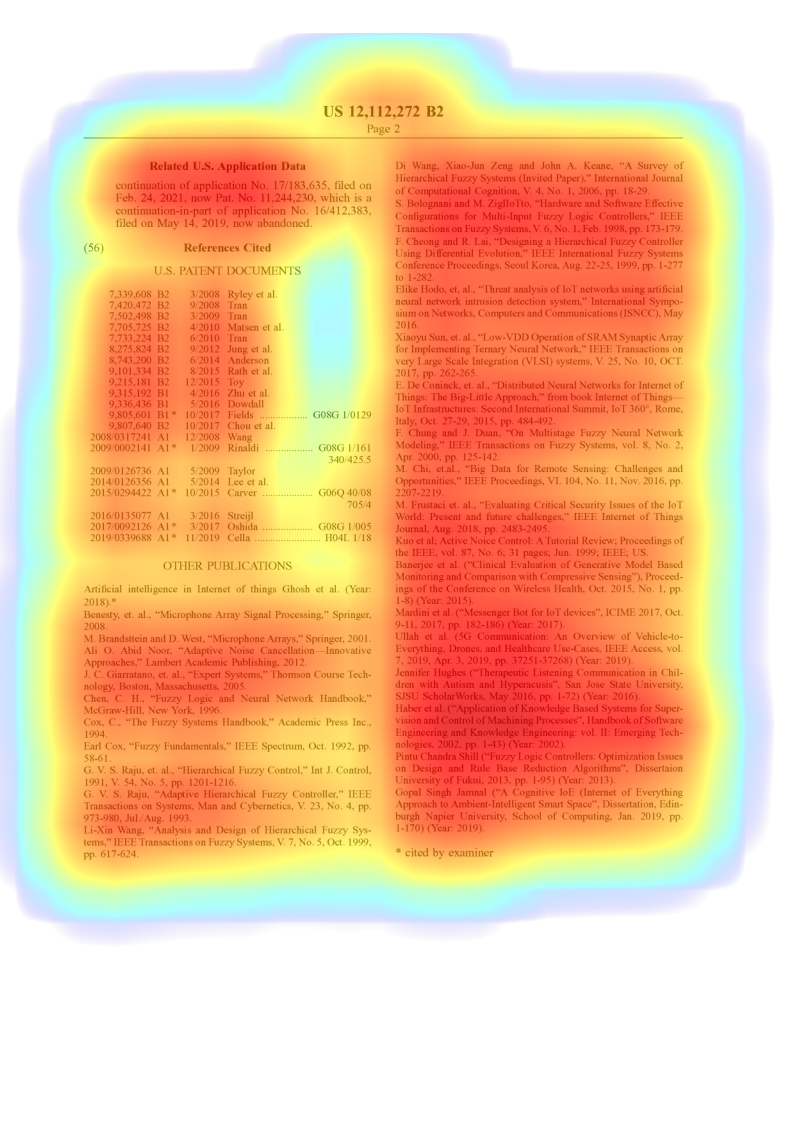}}\hfill
  \fbox{\includegraphics[width=0.18\linewidth]{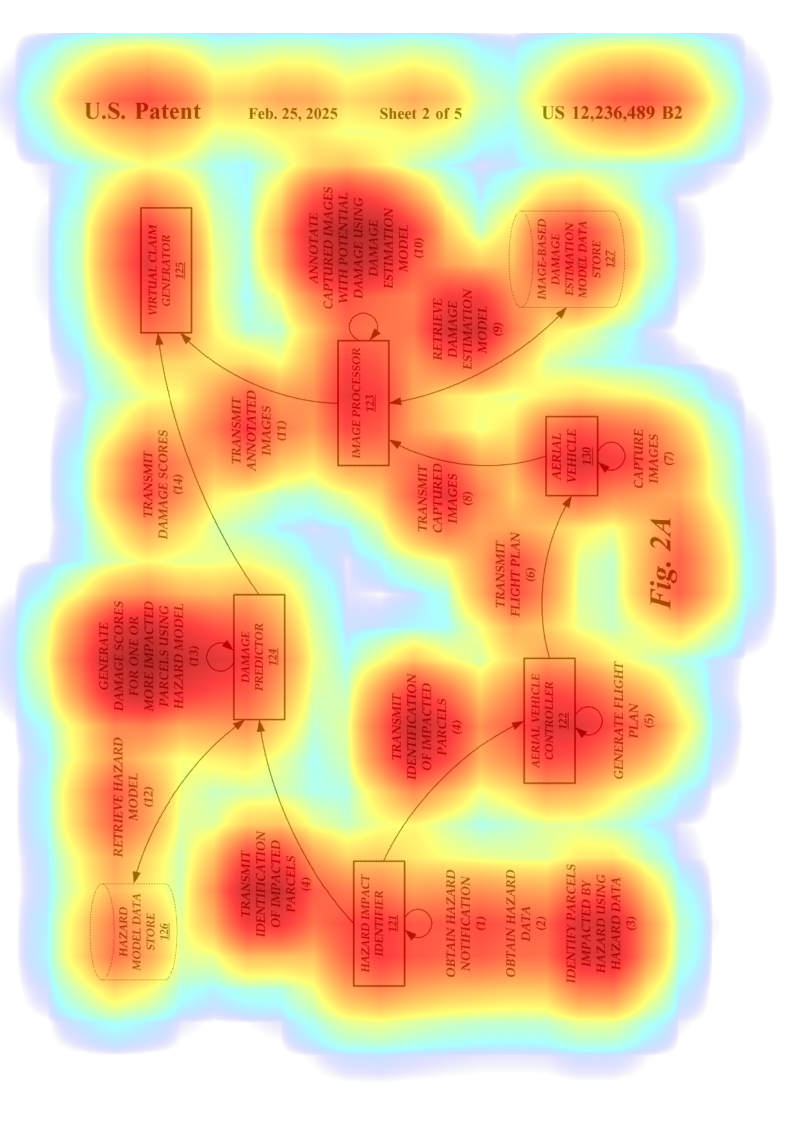}}\hfill
  \fbox{\includegraphics[width=0.18\linewidth]{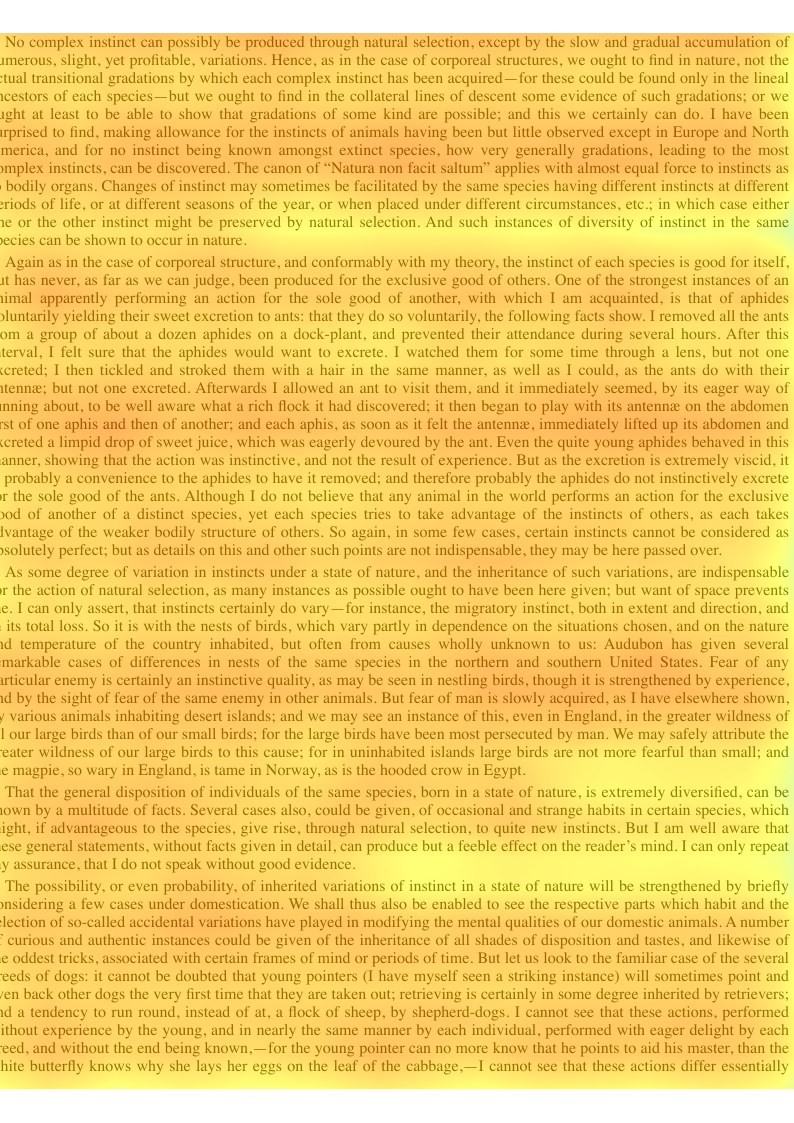}}\hfill
  \fbox{\includegraphics[width=0.18\linewidth]{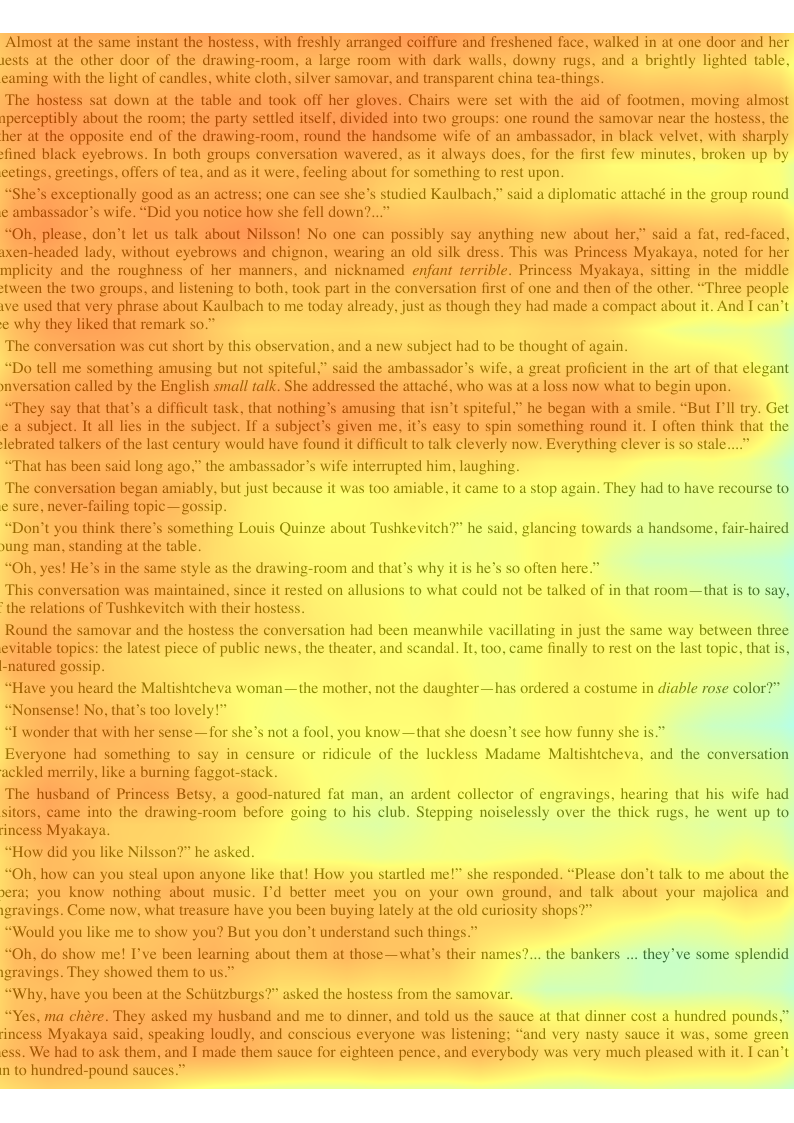}}
  \\[4pt]
  \fbox{\includegraphics[width=0.18\linewidth]{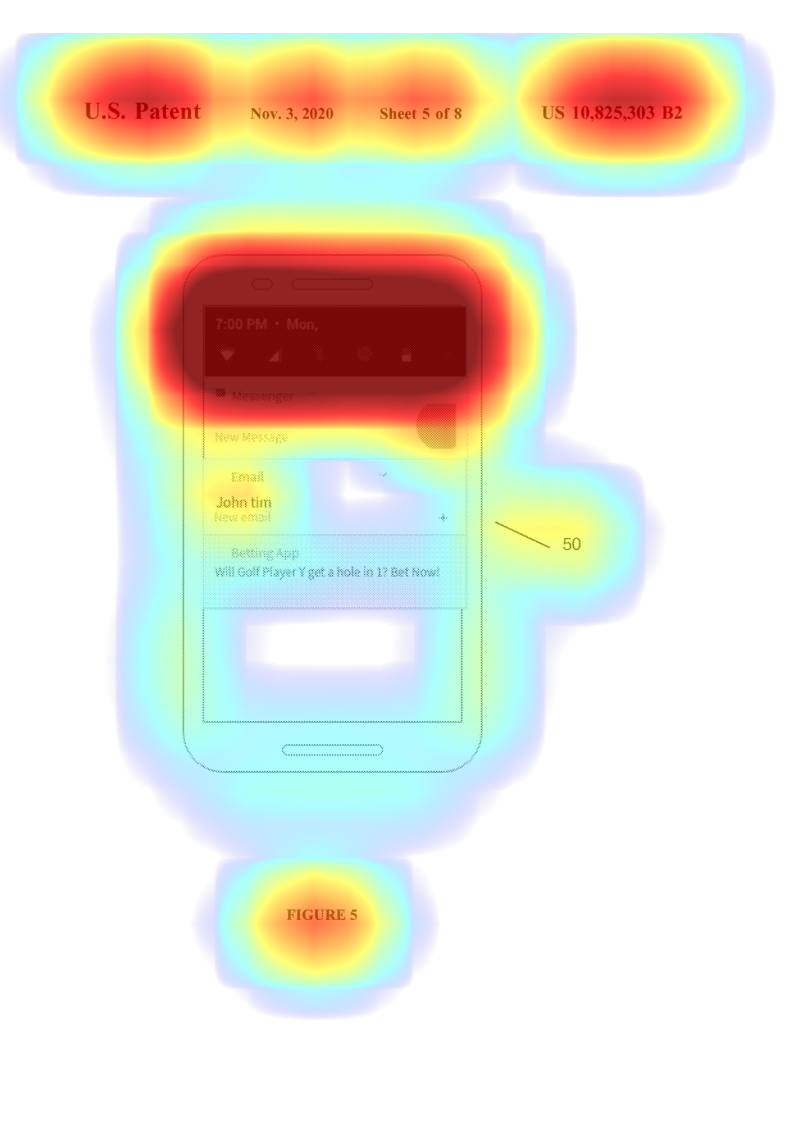}}\hfill
  \fbox{\includegraphics[width=0.18\linewidth]{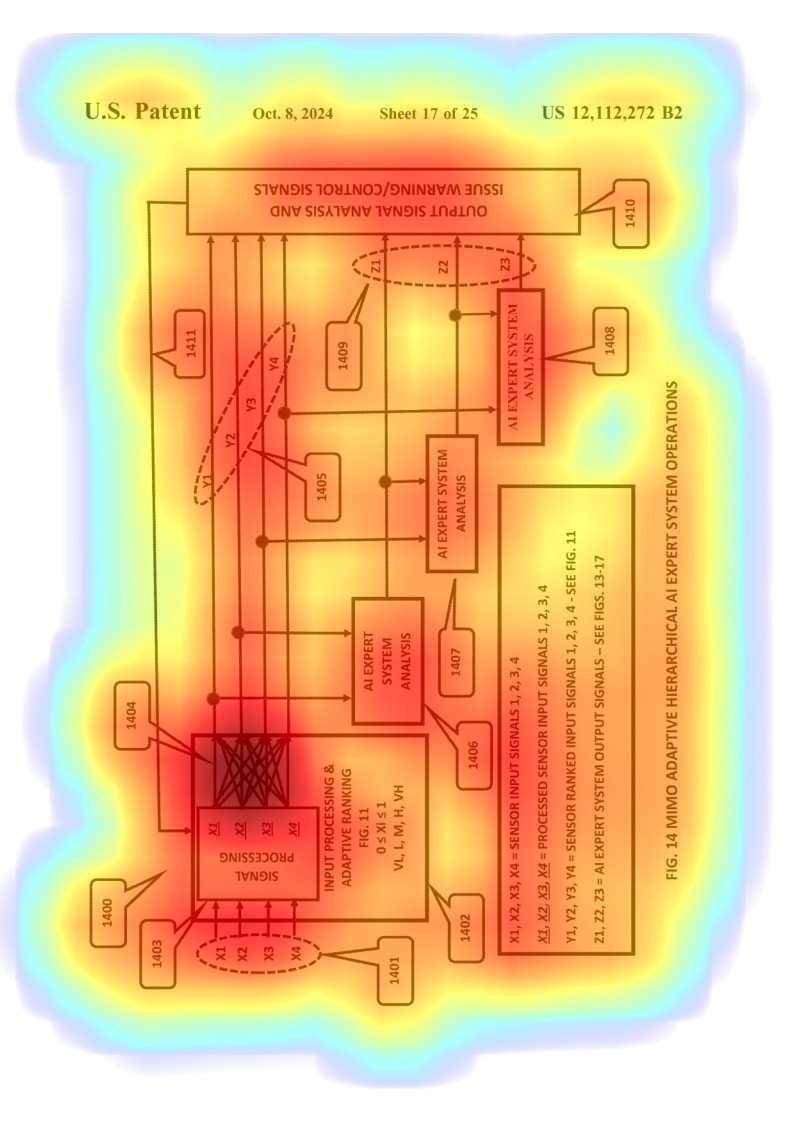}}\hfill
  \fbox{\includegraphics[width=0.18\linewidth]{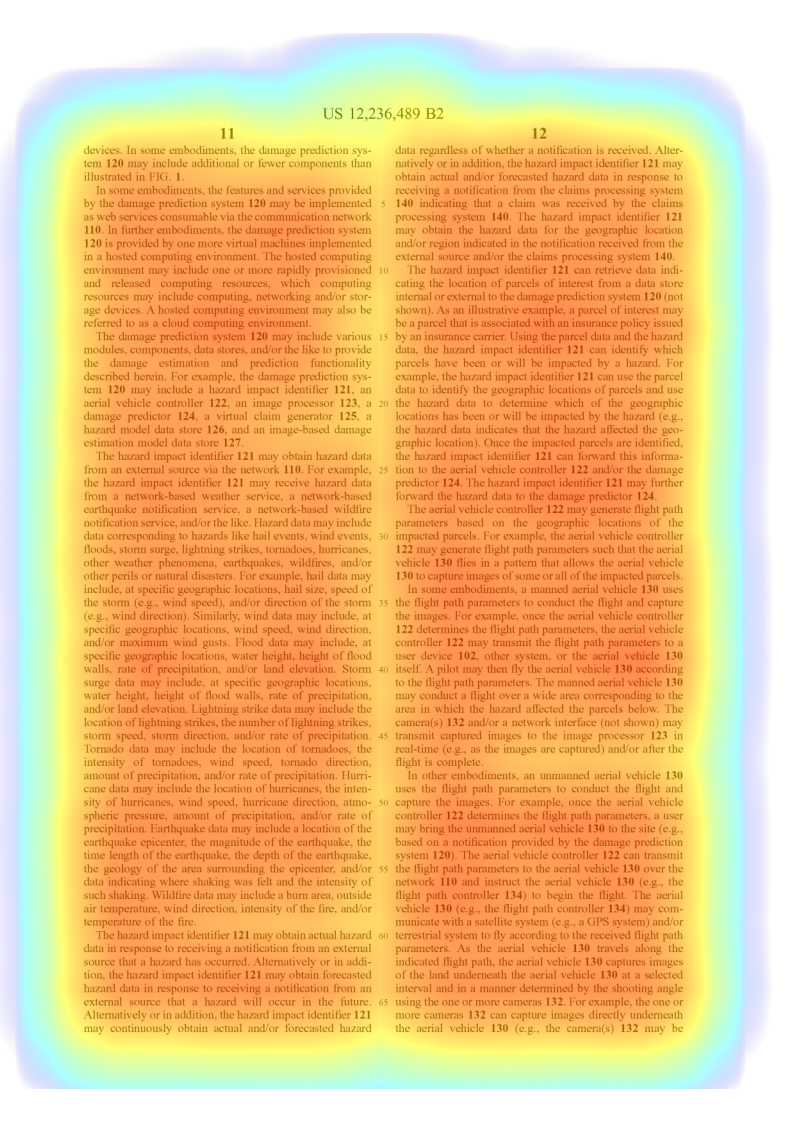}}\hfill
  \fbox{\includegraphics[width=0.18\linewidth]{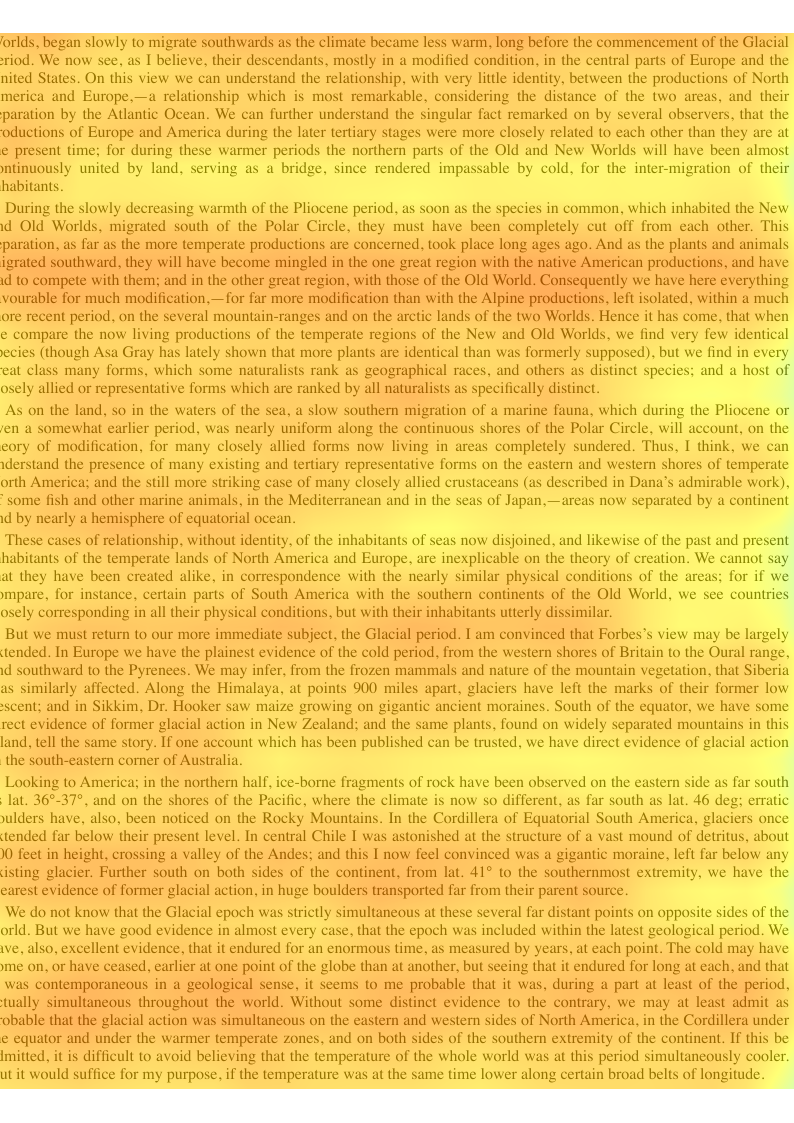}}\hfill
  \fbox{\includegraphics[width=0.18\linewidth]{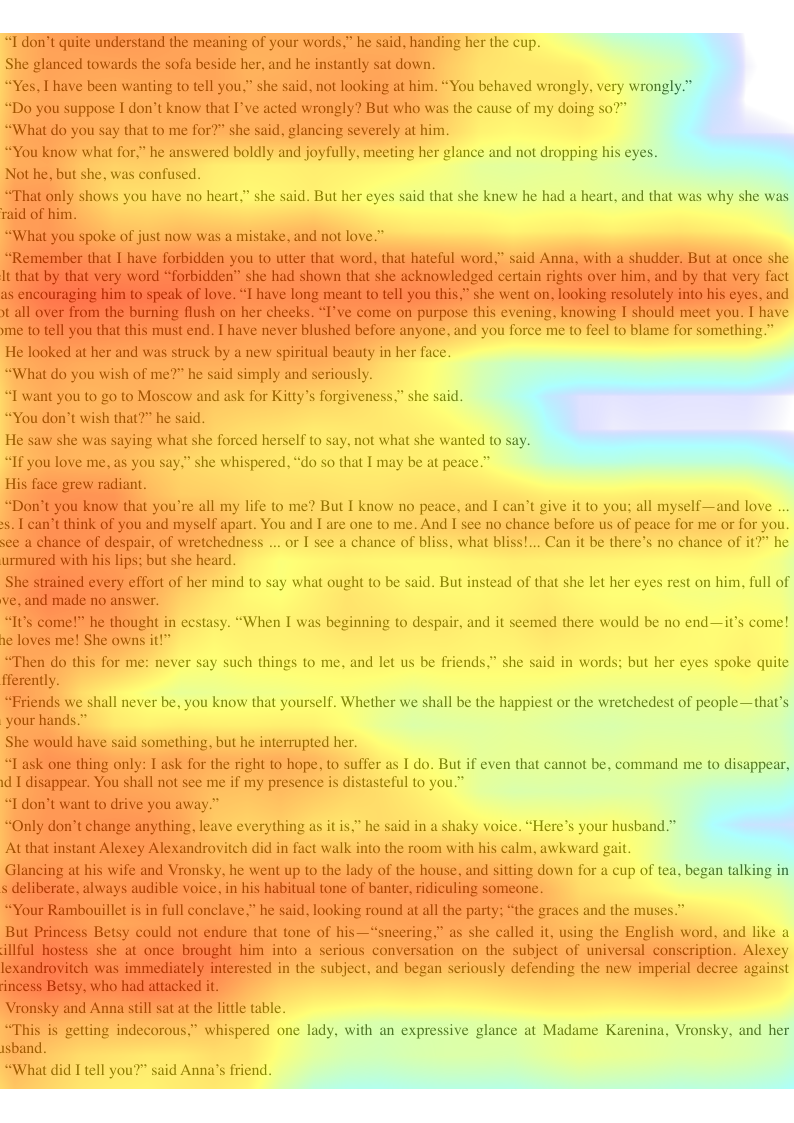}}
  \\[4pt]
  \fbox{\includegraphics[width=0.18\linewidth]{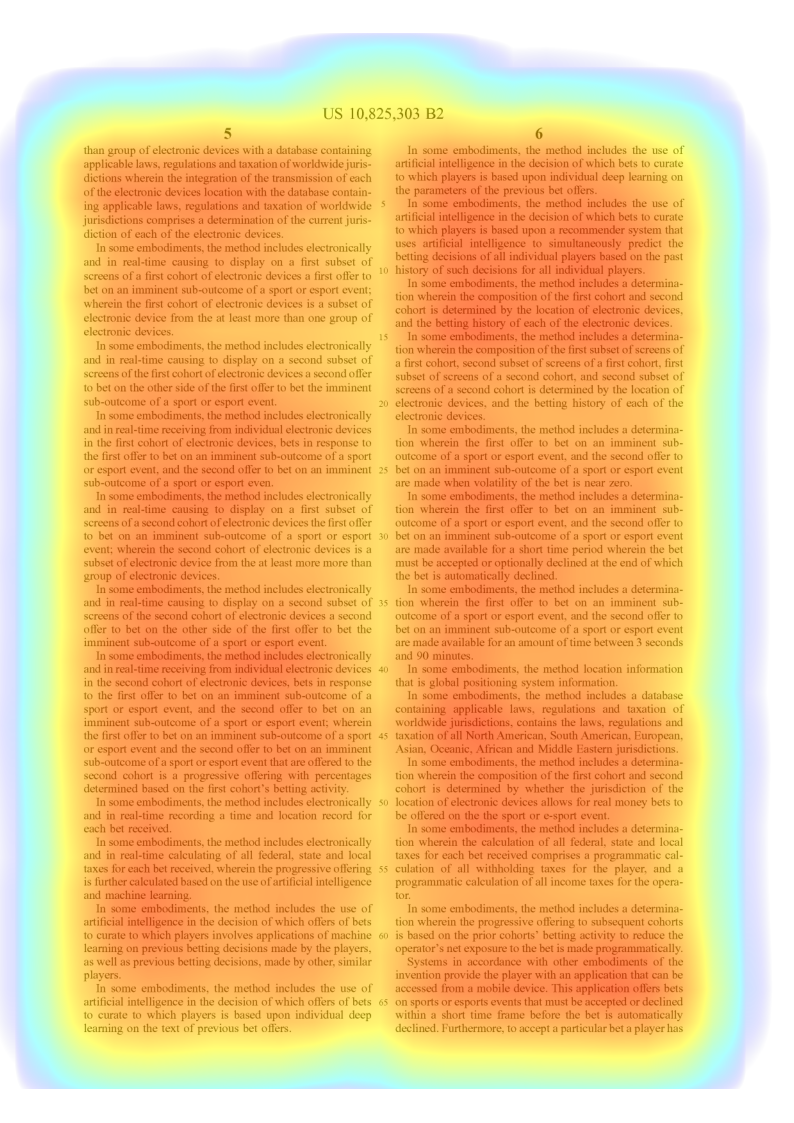}}\hfill
  \fbox{\includegraphics[width=0.18\linewidth]{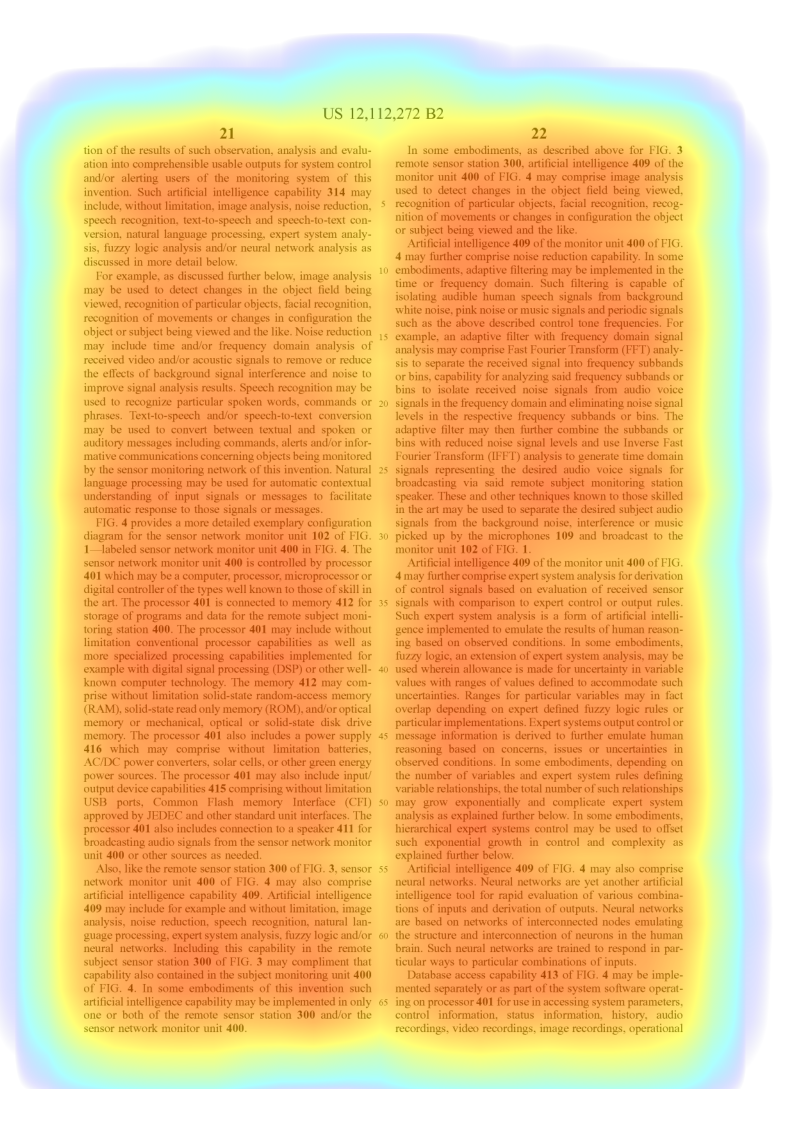}}\hfill
  \fbox{\includegraphics[width=0.18\linewidth]{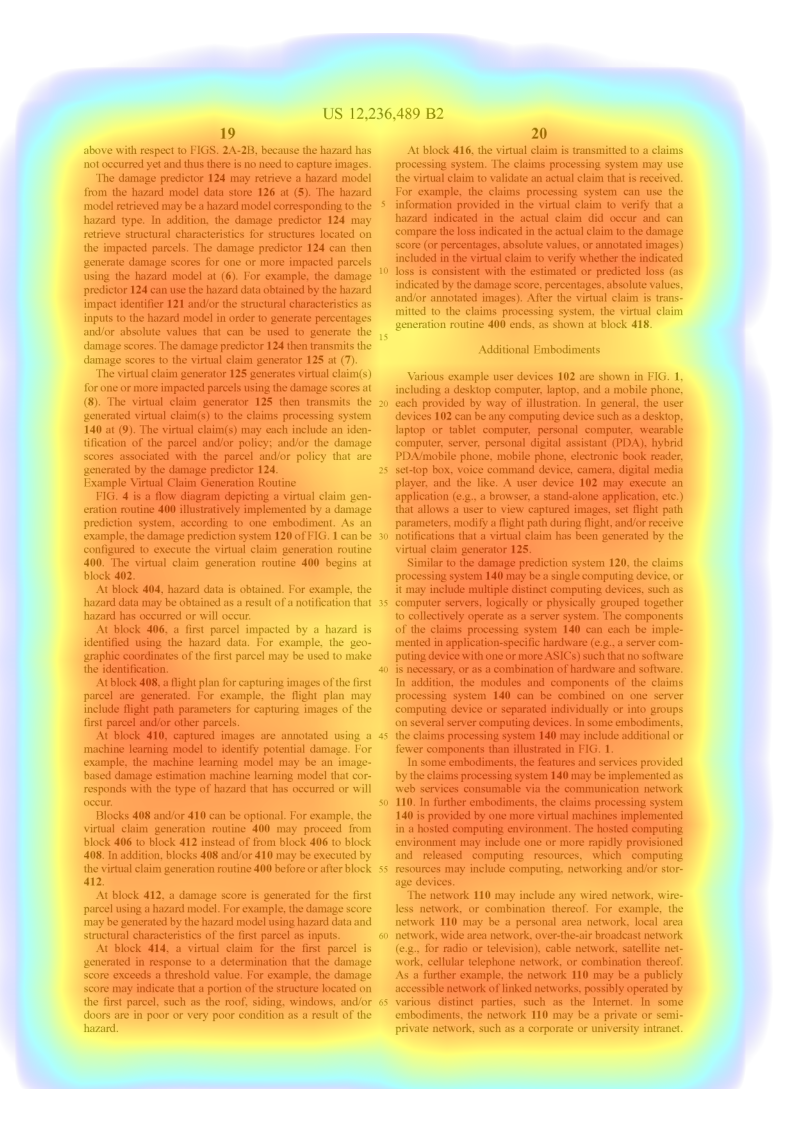}}\hfill
  \fbox{\includegraphics[width=0.18\linewidth]{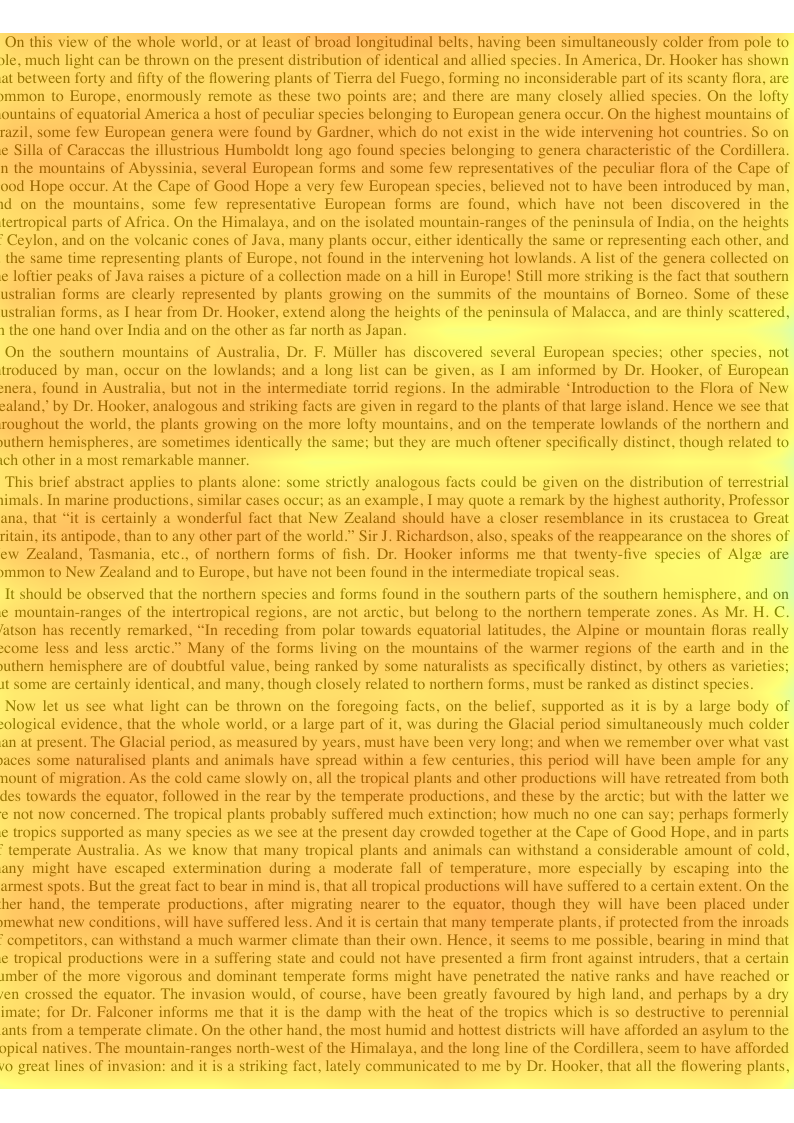}}\hfill
  \fbox{\includegraphics[width=0.18\linewidth]{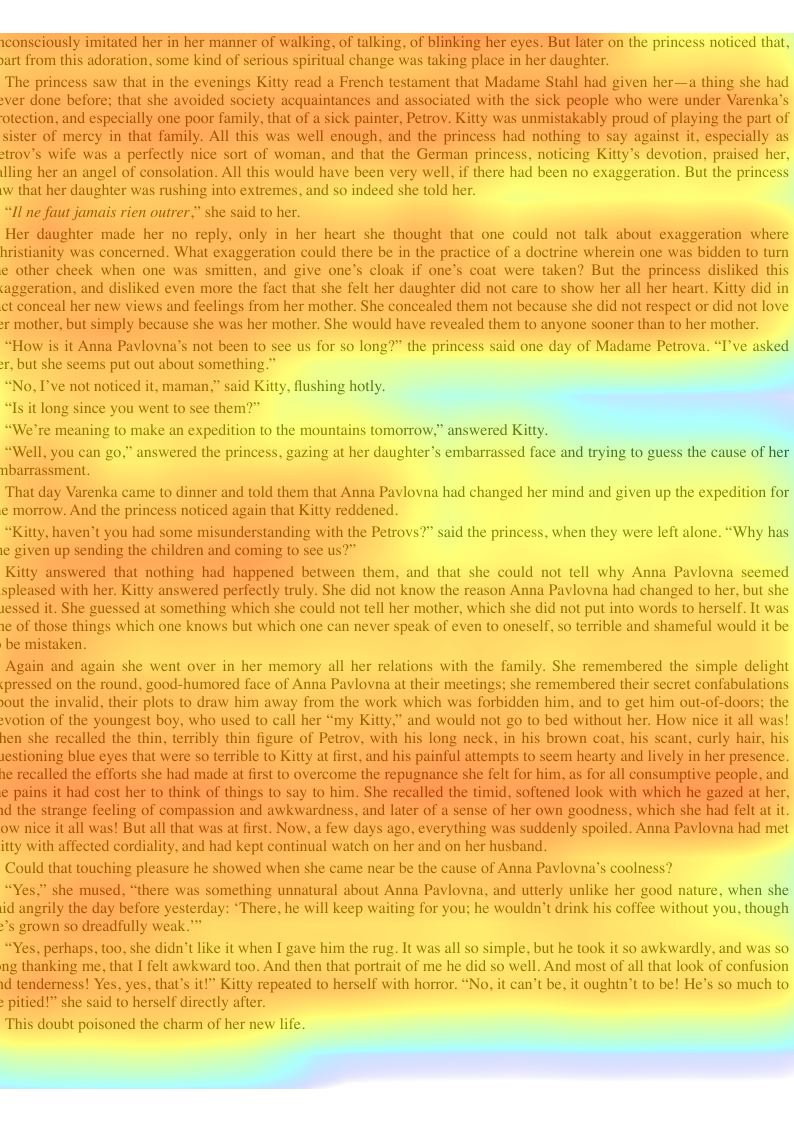}}
  \\[4pt]
  \fbox{\includegraphics[width=0.18\linewidth]{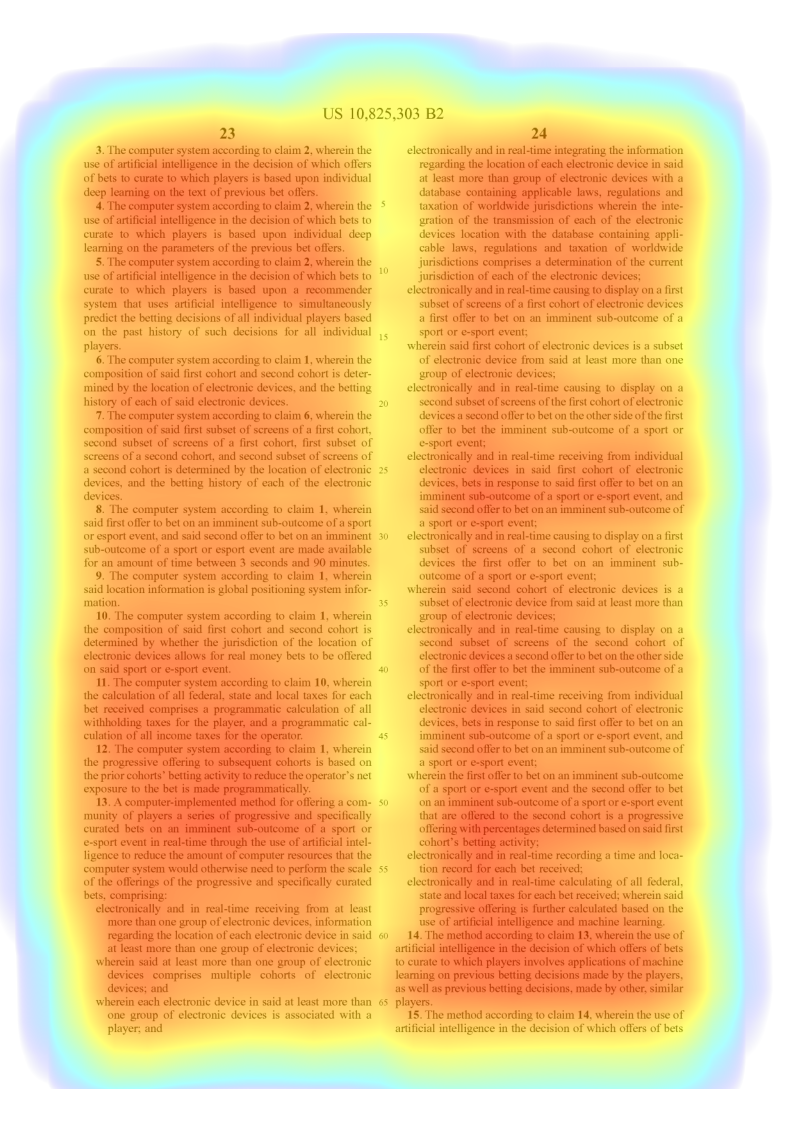}}\hfill
  \fbox{\includegraphics[width=0.18\linewidth]{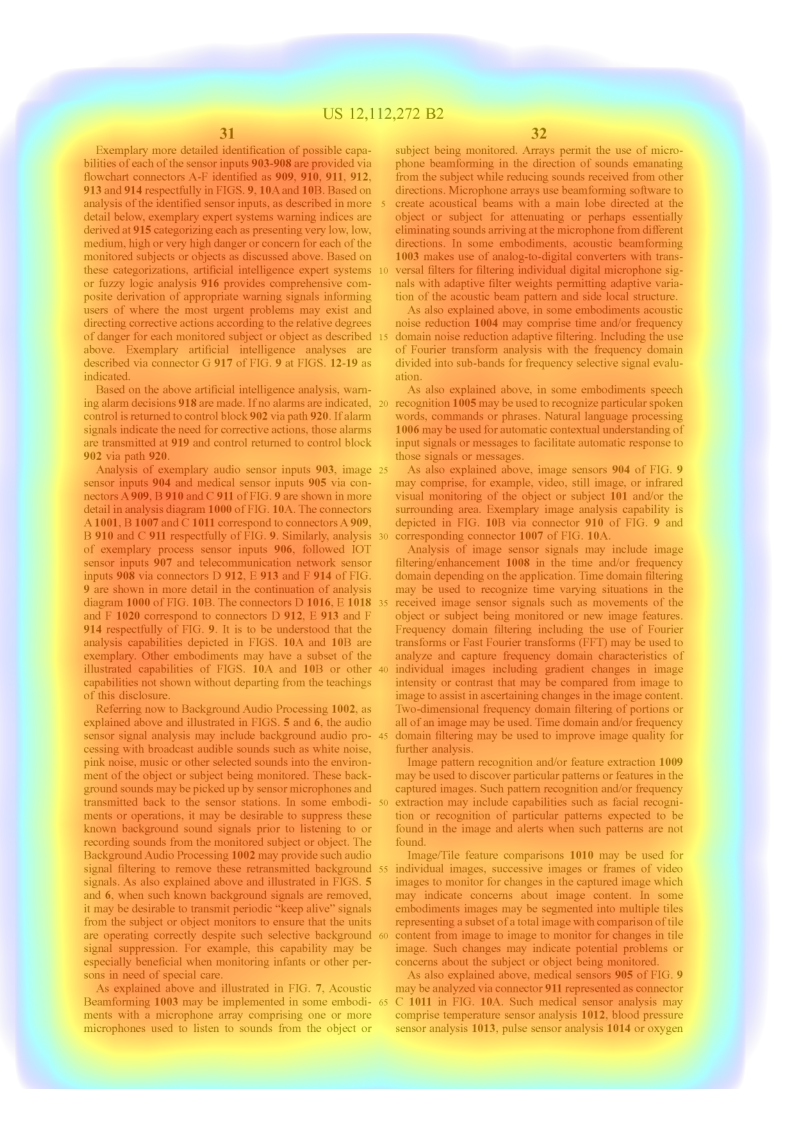}}\hfill
  \fbox{\includegraphics[width=0.18\linewidth]{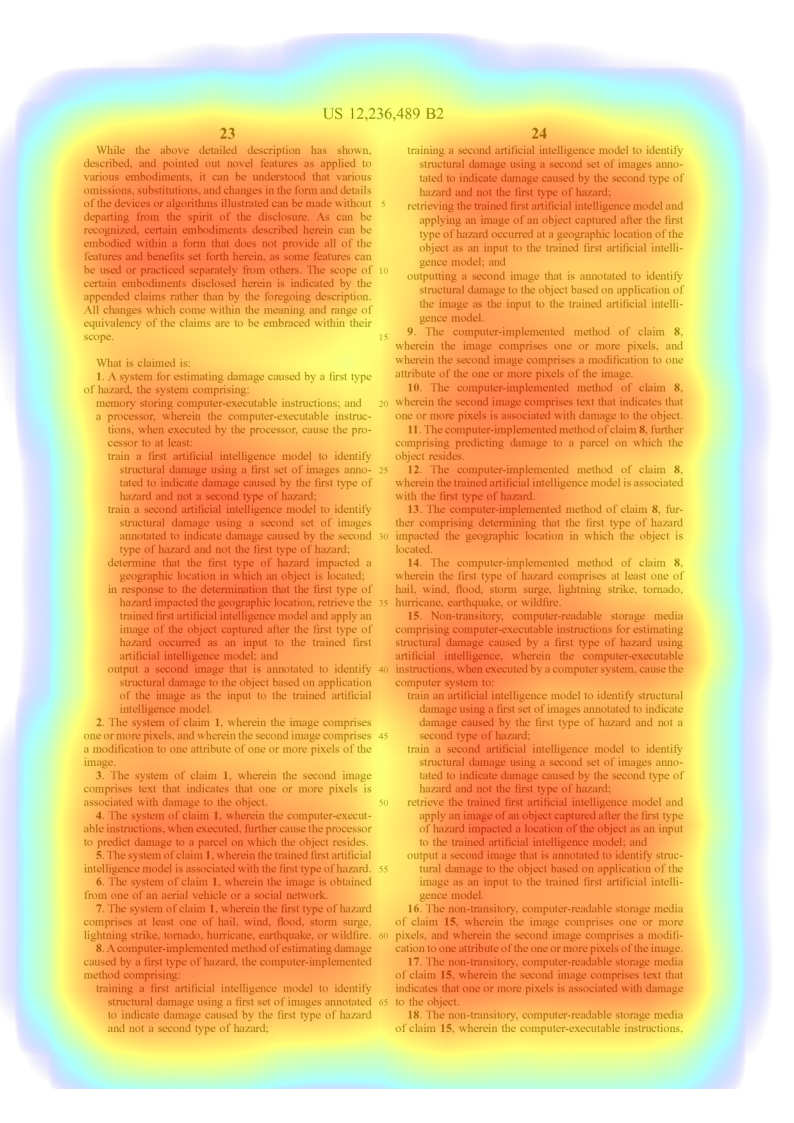}}\hfill
  \fbox{\includegraphics[width=0.18\linewidth]{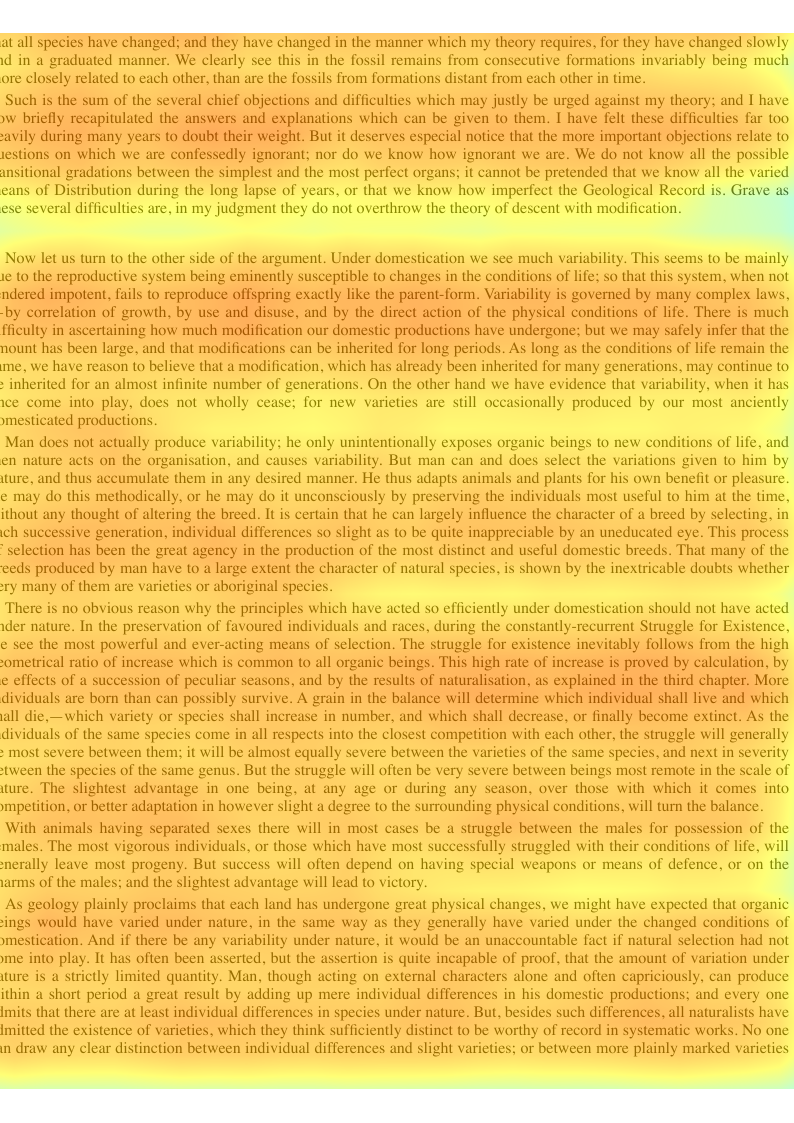}}\hfill
  \fbox{\includegraphics[width=0.18\linewidth]{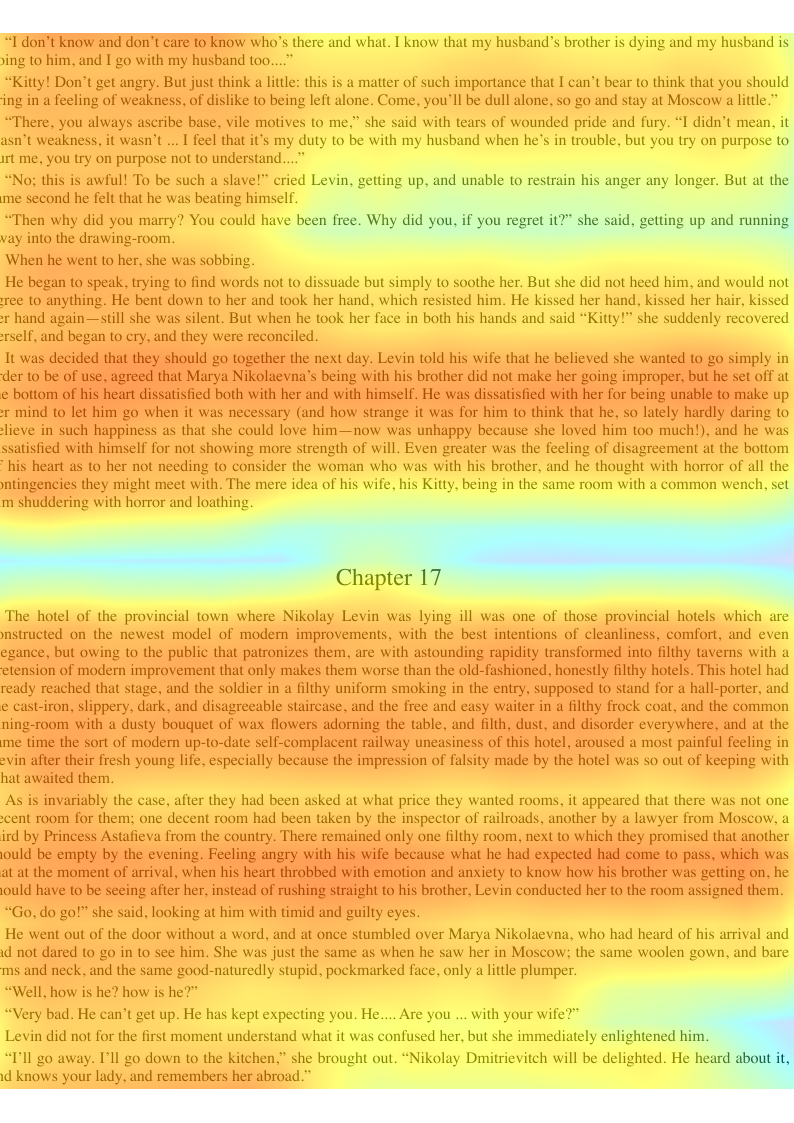}}

  \caption{Spatial attribution maps for 20 native-resolution pages. Rows correspond to the four sampled pages from each document; columns correspond to three U.S.\ patents and two books. Each cell represents a $32\times32$-pixel visual-token region. All maps use the same logarithmic attention scale: \textcolor{purple!70!blue}{\textbf{purple/blue: $10^{-5}$ (low)}} $\rightarrow$ \textcolor{cyan!50!black}{\textbf{cyan/green: $10^{-4}$}} $\rightarrow$ \textcolor{orange!85!black}{\textbf{yellow/orange: $10^{-3}$}} $\rightarrow$ \textcolor{red!75!black}{\textbf{red/dark red: $10^{-2}$ (high)}}.}
  \label{fig:attn-heat-maps}
\end{figure*}

We further examine where the detail stream retrieves information by projecting DRFF's LQA cross-attention weights onto the native-resolution page. The analysis uses 20 pages sampled evenly from five documents---three U.S.\ patents and two books, with four pages selected from each document---covering one-column book pages, two-column patent text, and patent pages that combine text with figures. For each 120-DPI page, we map the cross-attention value of every visual token to its corresponding $32\times32$-pixel region and visualise all pages using the same logarithmic scale from $10^{-5}$ to $10^{-2}$. Figure~\ref{fig:attn-heat-maps} shows that high-attention regions consistently coincide with text-bearing or visually informative content rather than spreading uniformly across the page. Patent headers, sheet numbers, and title blocks receive particularly strong attention because their fine text is difficult to resolve in the 40-DPI thumbnail; small diagrams, captions, and internal figure labels also remain accessible to the detail stream, as illustrated by the mobile-phone diagram on one of the patent pages. Body paragraphs and patent claims produce broader but lower-magnitude responses, suggesting that the thumbnail stream supplies coarse textual and layout context while DRFF selectively retrieves finer native-resolution evidence.

\subsection{Diagnostic Analyses and Failure Modes}\label{app:diagnostics}

\paragraph{LooGLE Non-Overflow Subset Control.}
To separate genuine reading comprehension from context-truncation effects on LooGLE, we evaluate both models on the \textbf{38.62\% common non-overflow subset} where neither model truncates its input. On this controlled subset, \method{} \textit{w/} RLVR achieves \textbf{31.45} compared with \textbf{30.82} for native 120-DPI Qwen3-VL, confirming that \method{} maintains superior comprehension even when the native baseline incurs zero truncation penalty (while avoiding the 61.38\% overflow that collapses 120-DPI Qwen3-VL to 10.73 on the full benchmark).

\paragraph{Slot-Wise Correspondence in Gated Fusion (Eq.~\ref{eq:gate}).}
In DRFF, the element-wise gate $D = (1 - G) \odot U^h$ relies on semantic alignment between slot $i$ of $U^l$ and slot $i$ of $U^h$. This alignment is structurally enforced by two factors: (i) shared query-basis initialization ($Q^l = Q^h + \Delta Q$), which equips slot $i$ in both streams with an identical prior, and (ii) end-to-end gradient co-adaptation through the Stage-I OCR information bottleneck, where suppressing mismatched fine-grained regions immediately increases OCR loss. Across held-out test pages, post-training cross-attention maps yield a mean spatial cross-correlation of \textbf{0.78} for matched slot pairs $(U^h_i, U^l_i)$, compared with only \textbf{0.11} for mismatched pairs ($i \neq j$).

\paragraph{Qualitative Failure Modes.}
Our diagnostic error analysis also identifies two challenging edge cases under the fixed $N_q = 128$ configuration: (1) \textbf{Dense, uniform microtext documents} (e.g., multi-column legal contracts with $<6$pt font and minimal macro-layout hierarchy), where the 40-DPI thumbnail provides limited structural anchors, causing the gate to remain largely open ($G \approx 0$) and stretching the fixed 128-token detail budget; and (2) \textbf{Dense multi-line charts and transparent overlays}, where 40-DPI downsampling fuses closely packed intersecting curves and occasionally leads to cross-line value attribution errors. Exploring density-adaptive query budgets ($N_q(I)$) is a promising direction for future work.

\begin{table*}[!t]
  \centering
  \caption{Matched ablations disentangling visual architecture from training stages across VDU benchmarks. All Stage~I+II runs share identical training budgets and data schedules.}
  \label{tab:matched-ablations}
  \resizebox{\textwidth}{!}{%
  \begin{tabular}{llccccccccc}
    \toprule
    \textbf{\#} & \textbf{Model} & \textbf{Training} & \textbf{Tokens} & \textbf{DocVQA} & \textbf{InfoVQA} & \textbf{VisMRC} & \textbf{WTQ} & \textbf{TabFact} & \textbf{TextCaps} & \textbf{10-Task Mean} \\
    \midrule
    0 & Qwen3-VL 120 DPI & none & 1{,}312 & 92.3 & 78.9 & 310.2 & 52.4 & 81.2 & 136.2 & 102.86 \\
    1 & Qwen3-VL 72 DPI & none & 456 & 65.1 & 35.4 & 212.5 & 28.7 & 62.4 & 105.8 & 71.82 \\
    2 & Qwen3-VL 40 DPI (SFT) & Stage~I & 154 & 41.0 & 22.8 & 167.7 & 14.9 & 50.6 & 90.6 & 60.12 \\
    3 & Qwen3-VL 40 DPI (SFT) & Stage~I+II & 154 & 61.9 & 30.8 & 234.1 & 19.2 & 60.2 & 95.1 & 75.64 \\
    4 & Qwen3-VL 72 DPI (SFT) & Stage~I+II & 456 & 88.1 & 65.4 & 273.0 & 48.2 & 73.6 & 149.5 & 95.83 \\
    \rowcolor{blue!8} 5 & \method{} (Ours) & Stage~I+II & \textbf{282} & 87.8 & 68.2 & 285.4 & 46.5 & 79.5 & 132.5 & 96.37 \\
    \rowcolor{blue!12} 6 & \method{} \textit{w/} RLVR (Ours) & Stage~I+II+III & \textbf{282} & 89.6 & 72.5 & 305.6 & \textbf{56.8} & \textbf{84.0} & 141.5 & \textbf{104.02} \\
    \bottomrule
  \end{tabular}}
\end{table*}

\section{E Detailed Ablation Study}\label{app:detailed-ablation}

\subsection{Disentangling Architecture from Post-Training}\label{app:disentangle}

To strictly isolate the contribution of the coarse-plus-fine visual architecture from the downstream post-training stages, we evaluate matched single-stream Qwen3-VL baselines under identical training protocols in Table~\ref{tab:matched-ablations}. Under the exact same Stage~I+II protocol, \method{} (282 visual tokens, 10-task mean 96.37) outperforms single-stream 40-DPI Qwen3-VL (154 tokens, 75.64) by \textbf{+20.73 points}, confirming that low-resolution degradation is an irreducible structural loss that SFT/OPSD alone cannot recover without differential native-resolution evidence. Moreover, \method{} Stage~I+II already surpasses 72-DPI Qwen3-VL trained under the same Stage~I+II protocol (96.37 vs.\ 95.83) while consuming \textbf{38.2\% fewer visual tokens} (282 vs.\ 456), and exceeds mPLUG-DocOwl2 without requiring Stage~III RLVR. Adding Stage~III RLVR yields a further +7.65-point reasoning gain (96.37 $\to$ 104.02), surpassing the uncompressed 120-DPI baseline on 7 of 10 benchmarks and in overall mean (104.02 vs.\ 102.86). Crucially, multi-page GRPO rollouts with 1{,}312 visual tokens per page trigger severe OOM on 8$\times$A800 GPUs; thus, \method{}'s 78.3\% context compression serves as the architectural enabler for VDU-scale RLVR.

\begin{table*}[!t]
  \centering
  \caption{Controlled component ablations of \method{} under identical Stage~I+II training budgets (282 visual tokens per page).}
  \label{tab:component-ablations}
  \resizebox{\textwidth}{!}{%
  \begin{tabular}{lcccccccc}
    \toprule
    \textbf{Configuration} & \textbf{DocVQA} & \textbf{InfoVQA} & \textbf{VisualMRC} & \textbf{WTQ} & \textbf{TabFact} & \textbf{TextCaps} & \textbf{10-Task Mean} & $\boldsymbol{\Delta}$ \\
    \midrule
    \rowcolor{blue!8} \textbf{\method{} (Default)} & \textbf{87.8} & \textbf{68.2} & \textbf{285.4} & \textbf{46.5} & \textbf{79.5} & \textbf{132.5} & \textbf{96.37} & \textbf{0} \\
    w/o 2D Position Re-encoding (1D concat) & 65.9 & 38.3 & 197.1 & 28.2 & 54.9 & 70.8 & 63.70 & $-$32.67 \\
    w/o Thumbnail Gate ($D = U^h$) & 84.9 & 64.5 & 263.3 & 42.9 & 69.9 & 98.3 & 87.40 & $-$8.97 \\
    \method{} Stage~I only (w/o RD-OPSD) & 82.0 & 60.8 & 241.1 & 39.2 & 60.2 & 64.0 & 80.46 & $-$15.91 \\
    \bottomrule
  \end{tabular}}
\end{table*}

\subsection{Component Ablations}\label{app:component-ablations}

Table~\ref{tab:component-ablations} reports controlled ablations of \method{}'s architectural components under identical Stage~I+II training budgets and a fixed 282-token budget. Removing \textbf{2D Position Re-encoding} and falling back to flat 1D concatenation disrupts Qwen3-VL's pretrained 2D rotary spatial layout, causing a severe \textbf{$-$32.67-point} drop across the 10 benchmarks (96.37 $\to$ 63.70). Removing the \textbf{Thumbnail Gate} ($D = U^h$) floods the detail tokens with redundant global semantics already captured by the thumbnail, degrading the 10-task mean by \textbf{$-$8.97 points} (96.37 $\to$ 87.40). Omitting \textbf{Stage-II RD-OPSD} (Stage~I only) leaves the LLM uncalibrated to the composite token space, reducing performance by \textbf{$-$15.91 points} (96.37 $\to$ 80.46).

\subsection{Query Capacity}\label{app:query-capacity}

We further test the sensitivity of the learnable query count $N_q$ on WikiTableQuestions (WTQ), one of the densest tabular benchmarks. Scaling $N_q$ from $64 \to 128 \to 256$ yields Stage~I+II scores of $44.4 \to 46.5 \to 46.8$. Because the thumbnail already anchors global layout and large text while the gate $(1-G)$ dedicates the query budget exclusively to unresolved local residuals, $N_q = 128$ lies at the Pareto knee between token efficiency and representational fidelity.

\begin{table*}[!t]
  \centering
  \caption{Porting \method{} to GLM-4.1V-9B without hyperparameter re-tuning or DeepStack adapters.}
  \label{tab:glm-port}
  \resizebox{\textwidth}{!}{%
  \begin{tabular}{lccccccc}
    \toprule
    \textbf{Model} & \textbf{Visual Tokens} & \textbf{DocVQA} & \textbf{InfoVQA} & \textbf{VisualMRC} & \textbf{ChartQA} & \textbf{WTQ} & \textbf{TabFact} \\
    \midrule
    GLM-4.1V (120 DPI) & 1{,}692 & \textbf{92.6} & 75.4 & 259.7 & 66.0 & 39.1 & 71.6 \\
    GLM-4.1V (72 DPI) & 616 & 72.1 & 33.1 & 176.1 & 40.8 & 33.2 & 40.2 \\
    \rowcolor{blue!10} \textbf{\method{} (on GLM-4.1V)} & \textbf{324 (5.2$\times\downarrow$)} & 90.9 & \textbf{78.9 (+3.5)} & \textbf{274.7 (+15.0)} & \textbf{77.0 (+11.0)} & \textbf{42.4 (+3.3)} & \textbf{72.9 (+1.3)} \\
    \bottomrule
  \end{tabular}}
\end{table*}

\subsection{Cross-Backbone Generalization and Portability}\label{app:cross-backbone}

\method{}'s core mechanisms---Dual-Stream LoRA Encoding (DSE) and Gated Learnable-Query Resampling (DRFF)---are backbone-agnostic. Notably, the \emph{DeepStack Extension} in the main paper is an extensibility demonstration for Qwen3-VL's intermediate visual injection rather than a dependency of \method{}. On standard MLLMs without DeepStack, DRFF is applied solely to the final visual output, making integration simpler and more parameter-efficient. Likewise, DRFF operates directly on flattened visual sequences regardless of the spatial merger design (e.g., 2$\times$2 pooling, PixelShuffle, or MLP projection), and for backbones using 1D scalar positional embeddings rather than 2D RoPE, the $N_q$ detail tokens can be prepended directly as a 1D prefix $[Z^d; Z^l]$.

To empirically validate cross-family portability, we port \method{} without hyperparameter re-tuning onto \textbf{GLM-4.1V-9B}, which uses a distinct ViT backbone, patchifier, and LLM without DeepStack. As reported in Table~\ref{tab:glm-port}, \method{} reduces visual context by \textbf{5.2$\times$} (1{,}692 $\to$ 324 tokens) and outperforms native 120-DPI GLM-4.1V on 8 of 10 tasks, including InfoVQA (+3.5), VisualMRC (+15.0), ChartQA (+11.0), WTQ (+3.3), and TabFact (+1.3).

\section{F More Discussions}\label{app:extended-discussion}

\paragraph{Efficiency and Parameter-Overhead Framing.}
As detailed in the main text and Table~\ref{tab:efficiency}, \method{} is best characterized as a \textbf{parameter-efficient visual extension} (+211M parameters, or +2.63\% over the 8B backbone; $\sim$0.42~GiB extra weights) that primarily improves \textbf{LLM context and prefill memory efficiency}: it reduces visual tokens by $4.65\times$ ($1{,}312 / 282$) and lowers peak prefill memory to $\sim 0.6\times$ of native Qwen3-VL across 10--100 pages (e.g., 17.45 $\to$ 10.51~GiB at 50 pages). This comes with a moderate visual-front-end TTFT trade-off relative to single-stream Qwen3-VL due to dual-stream encoding, while remaining $16.96\times$--$25.2\times$ faster than mPLUG-DocOwl1.5.

\paragraph{Metric Definitions and Related-Work Distinctions.}
The headline 13\% aggregate improvement over mPLUG-DocOwl2 is computed as the mean relative gain across all ten VDU benchmarks in Table~\ref{tab:main}: $\frac{1}{10}\sum_{k=1}^{10}(\text{Score}_{\text{CoFE}}(k)-\text{Score}_{\text{DocOwl2}}(k))/\text{Score}_{\text{DocOwl2}}(k)=13.1\%$. Finally, relative to prior single-stream OPD approaches~\cite{yuan2026visionopd,wei2026zooming} that freeze the visual architecture and force low-resolution encoders to infer lost sub-pixel evidence, \method{} physically injects native-resolution residuals and uses label-free $\Delta_{\mathrm{ppl}}$ filtering to calibrate LLM decoding over the composite 2D space. Unlike feature-level multi-backbone fusion or 1D coarse-to-fine token pooling, \method{} freezes the pretrained ViT, applies branch-conditioned LoRA, and preserves native 2D spatial layout via the virtual composite grid.

\section{G Random Seeds}
\label{app:random-seed}

Every experiment is repeated five times using random seeds 42, 123, 777, 3407, and 1337. Following previous studies, all experimental results in the main paper report the mean over these five runs, while the reinforcement-learning dynamics in Figure~5 report the mean and standard deviation of success rate across the same runs.

\end{document}